\documentclass{article}
\usepackage{cellexam}
\usepackage[T1]{fontenc}
\usepackage{microtype}
\usepackage{graphicx}
\usepackage{booktabs}
\usepackage{amsmath}
\usepackage{listings}
\usepackage[varqu,scaled=0.95]{zi4}
\usepackage{fontawesome5}

\usepackage[numbers,square,sort&compress]{natbib}
\usepackage[hidelinks]{hyperref}
\usepackage[capitalize,noabbrev]{cleveref}
\usepackage[labelfont=bf,font=small]{caption}
\DeclareCaptionJustification{nowidow}{\setlength{\parfillskip}{0pt plus 0.75\linewidth}}
\graphicspath{{figures/}}

\title{CellExam: Evaluating Large Language Models\\Across Five Single-Cell Tasks}
\renewcommand{\runningtitle}{CellExam: Evaluating Large Language Models Across Five Single-Cell Tasks}
\author{Zehong Wang\textsuperscript{1,*}, Xiaoguang Guo\textsuperscript{2}, Ziming Li\textsuperscript{2}, Ziyu Zeng\textsuperscript{1}, Weixiang Sun\textsuperscript{1}, Fang Wu\textsuperscript{3}, Zheyuan Zhang\textsuperscript{1}, Kyrie Zhao\textsuperscript{4}, Chuxu Zhang\textsuperscript{2}, Yanfang Ye\textsuperscript{1,*}\endgraf\vspace{0.5em}
{\small\textsuperscript{1}University of Notre Dame\quad \textsuperscript{2}University of Connecticut\quad \textsuperscript{3}Stanford University\quad \textsuperscript{4}Independent Researcher\endgraf
\textsuperscript{*}Correspondence: \href{mailto:zwang43@nd.edu}{zwang43@nd.edu}, \href{mailto:yye7@nd.edu}{yye7@nd.edu}\endgraf
{\color{accent}\href{https://github.com/Zehong-Wang/CellExam}{\faGithub~Code}\qquad \href{https://huggingface.co/datasets/ZehongWang/CellExam}{\faDatabase~Data (Hugging Face)}\qquad \href{https://zehong-wang.github.io/CellExam}{\faGlobe~Project page}}\endgraf}}
\date{}

\begin{document}
\maketitle

\begin{abstract}
\noindent Single-cell studies rest on five common analyses, namely cell annotation, cell--cell interaction, perturbation, microenvironment, and lineage.
Large language models (LLMs) offer a new route to these analyses, because they carry the knowledge of the literature and can read a cell as a list of gene names.
This knowledge, however, describes genes in general, such as the cell types they mark, whereas the answer in an analysis often depends on the measured state of the cells.
It is therefore unclear whether and how well LLMs can carry out these analyses.
Here we present CellExam, a benchmark of 6,803 questions in five tasks from 18 public human and mouse datasets, and we evaluate ten LLMs, two single-cell foundation models, and two linear models.
We draw four takeaways.
(1) The best LLMs exceed random selection in all five tasks, but a linear model is ahead of every LLM in 9 of the 13 subtasks.
(2) The knowledge of an LLM is worth hundreds of labeled examples in cell annotation, cell--cell interaction, and identifying a perturbation from its response, but only about two in predicting which genes a perturbation changes.
(3) LLMs answer mainly from the gene names, not from the expression values.
(4) LLMs do well when textbook knowledge of the shown genes gives the answer, but poorly when the answer depends on the measured state of the cells.
We release the questions, the answers of all models, and the construction pipeline as a common yardstick for future LLMs and agents.
\end{abstract}

\section{Introduction}\label{sec:intro}

Single-cell technologies measure gene expression in individual cells.
Researchers can therefore study many biological questions at the level of single cells~\citep{regev2017,tanay2017}.
A recent study of the aging mouse brain gives an example.
\citet{sun2025} measured the expression and the position of 4.2 million cells in the brains of mice at 20 ages, from young adulthood to old age.
They trained aging clocks on these data, and the clocks predict the age of each cell from its gene expression.
With these clocks, the authors found that T cells, which enter the brain more often with age, have a pro-aging effect on nearby cells, whereas neural stem cells have a rejuvenating effect.
The study rests on five kinds of analysis.
The authors identified the type of each cell (cell annotation) and measured the effect of each cell type on its neighbors (cell--cell interaction).
They tested the responses of cells to two interventions (perturbation), exercise and partial reprogramming.
They also placed each cell in its tissue neighborhood (microenvironment) and followed the changes of cells over time (lineage).
Many other single-cell studies rest on the same five analyses~\citep{elmentaite2021,suo2022,allen2023,heumos2023}.

Computational methods support each of these analyses.
For example, CellTypist annotates cell types with reference atlases~\citep{dominguezconde2022}, and CellChat infers communication between cells from ligand--receptor pairs~\citep{jin2025}.
Other methods predict the responses of cells to genetic and chemical perturbations~\citep{lotfollahi2023,roohani2024}, identify tissue domains and niches in spatial data~\citep{hu2021,varrone2024}, and map cell fates during differentiation~\citep{lange2022,weiler2024}.
Each of these methods is built for one analysis.
Single-cell foundation models, such as scGPT~\citep{cui2024scgpt} and Geneformer~\citep{theodoris2023}, aim to support all five analyses with one model.
They are pretrained on tens of millions of cells and then adapted to each task, but careful evaluations show that they often do not outperform simple linear models~\citep{kedzierska2025,csendes2025,ahlmanneltze2025}.
Large language models (LLMs) offer a different route.
They are pretrained on a large body of text, which includes much of the biomedical literature, so they carry knowledge about each gene.
They can read the expression profile of a cell written as a list of gene names, without any training on cells~\citep{levine2024,rizvi2025}.
For example, GPT-4 assigns cell types from the marker genes of each cell cluster~\citep{hou2024}, and LLMs can name the common biological function of a set of genes~\citep{hu2025}.
However, text describes genes mostly in qualitative terms, such as the cell types they mark and the pathways they belong to, whereas single-cell analyses rest on quantitative measurements of how strongly each gene is expressed in each cell.
Even when an LLM remembers these qualitative facts, the answer in an analysis often depends on the measured state of the cells, which changes from one cell, tissue, or condition to another.

\begin{figure}[!t]
  \centering
  \includegraphics[width=\textwidth]{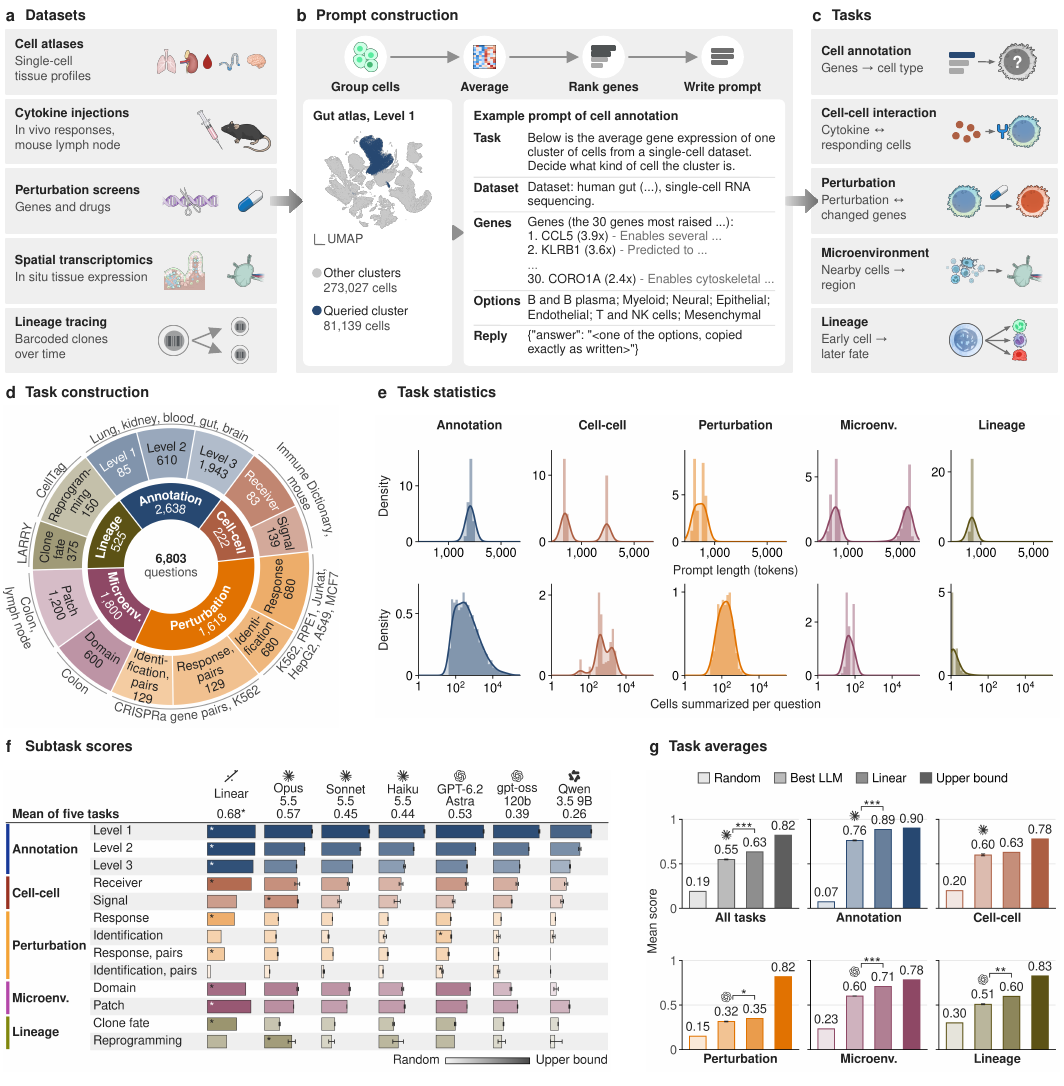}
  \caption{\textbf{Benchmarking large language models across five single-cell tasks.}
  \textbf{a}, The 18 datasets: human cell atlases of five tissues (5 datasets), cytokine injections in mice (1 dataset), human gene and drug perturbation screens (8 datasets), human spatial transcriptomics (2 datasets) and mouse lineage tracing (2 datasets).
  \textbf{b}, Prompt construction, shown for one example of the gut atlas (81,139 of 354,166 cells; prompt shortened).
  \textbf{c}, The five tasks; arrows mark the direction in which each task asks.
  \textbf{d}, The 6,803 questions by task (inner ring) and subtask (outer ring), with their data sources outside; segment sizes are not to scale.
  \textbf{e}, Statistics of the questions: prompt length and cells summarized per question in each task.
  \textbf{f}, Six LLMs and the linear baseline on each subtask, as (score $-$ random)/(upper bound $-$ random), values below 0 drawn as 0; top row, the mean over the subtasks of each task and then over tasks.{} *, best in the row.
  \textbf{g}, Mean raw score of the random baseline, the best LLM (logo), the linear baseline and the upper bound over the subtasks of each task, and over all tasks.
  Error bars, s.d. over three runs.
  Annotation, cell annotation; Cell-cell, cell--cell interaction; Microenv., microenvironment; pairs, CRISPRa gene pairs. Stars in g, best LLM against Linear, paired bootstrap; * $p<0.05$, ** $p<0.01$, *** $p<0.001$.}
  \label{fig:overview}
\end{figure}

In this paper, we ask whether LLMs can carry out the five analyses common in single-cell studies, and how well they perform each of them.
We build CellExam, a benchmark of five single-cell tasks (\cref{fig:overview}), including cell annotation, cell--cell interaction, perturbation, microenvironment, and lineage, following the five analyses above.
CellExam contains 6,803 questions from 18 public human and mouse datasets.
Each question summarizes a group of measured cells, such as a cell cluster, the cells of one perturbation, or the early cells of a clone, by its most up-regulated genes, and asks the model to choose among a fixed set of options.
We evaluate 14 models: ten LLMs, two single-cell foundation models, and two linear models.
The ten LLMs include six closed models from the Claude~\citep{anthropic2026opus55,anthropic2026sonnet55,anthropic2026haiku55} and GPT families~\citep{openai2026gpt62,openai2026gpt6} and four open-weight models~\citep{openai2025gptoss,qwen2026qwen35,gemma2024}, and the single-cell foundation models are scGPT~\citep{cui2024scgpt} and C2S-Scale~\citep{rizvi2025}.

This paper makes four contributions.
Our first contribution is to build CellExam, which covers the five analyses in one format.
A single-cell study combines the five analyses, so a model meant to support such a study must be tested on all of them.
Ability in one analysis need not carry over to another: in CellVerse, LLMs showed some ability in cell type annotation but predicted drug responses no better than random guessing~\citep{zhang2025cellverse}.
Existing benchmarks, however, mostly test one or two of these analyses, each with its own data, prompt format, and metric, so their scores cannot be placed on one scale.
In CellExam, all tasks share one prompt format and one scale, and this brings two benefits.
The first benefit concerns the conclusions of the benchmark.
A conclusion drawn from one task may reflect the data or the format of that task rather than the models.
When a conclusion holds in all five tasks, it can be attributed to the models themselves.
The second benefit concerns the use of LLMs in practice.
A researcher who plans a single-cell study needs to know in which of its analyses an LLM can help.
Because the five tasks share one scale, CellExam shows which analyses LLMs can already support and in which they still fall short of a trained model.
On this shared scale, our \emph{takeaway 1} is that the best LLMs exceed random selection in all five tasks, but a linear model trained on the full data is ahead of every LLM in 9 of the 13 subtasks.

Our second contribution is to use this benchmark to quantify the knowledge of LLMs in the five tasks.
This knowledge comes from the literature, whereas a trained model must learn the same tasks from labeled examples.
Labeled examples are costly, because they come from expert annotation or from experiments such as cytokine injections, perturbation screens, and lineage tracing.
Earlier benchmarks compare LLMs with baselines on a single task, such as cell annotation or perturbation prediction~\citep{xiao2025celltyping,wu2025perturbqa,debrouwer2026assaybench}.
Each benchmark uses its own reference method, data, and metric, so their results cannot be compared directly across tasks.
CellExam instead quantifies the knowledge of an LLM in all five tasks by one measure, the number of labeled examples that it replaces.
We split each dataset into two parts, one for the questions and one for the labeled examples.
We train a linear model, a strong reference in single-cell tasks, on a growing number of these examples and record the number at which it matches the LLM on the same questions.
With this measure, our \emph{takeaway 2} is that the knowledge of an LLM is worth hundreds of labeled examples in cell annotation, cell--cell interaction, and identifying a perturbation from its response, but only about two in predicting which genes a perturbation changes.

Our third contribution is to identify what makes LLMs work in single-cell tasks.
After quantifying the knowledge of LLMs, we ask which information in the input their answers come from.
A prompt presents each cell in two forms, the names of its genes and their expression values.
From the gene names, an LLM can recall what the literature reports about each gene, for example that a gene marks T cells.
From the expression values, it can read the measured state of the particular cell, which is what a single-cell analysis needs.
Earlier studies examine this question in single tasks.
In cell annotation, the order of the marker genes hardly changes the answers~\citep{crowley2025}.
In perturbation, the predictions follow the general tendency of a gene to respond rather than the effect of the perturbation~\citep{yuan2026plausibility}.
Each study covers one task with its own analysis, so its finding may reflect that task rather than LLMs in general.
CellExam instead applies the same changes to the input in all five tasks.
Since closed LLMs show only their inputs and outputs, we change one kind of information in the input at a time and compare the answers.
Because the five tasks share one format, a result that holds in all of them reflects the models themselves, and it guides our analysis of each task.
With these changes, our \emph{takeaway 3} is that replacing gene names with random identifiers removes most of the ability of the strongest LLM, whereas removing the expression values does not.
LLMs thus answer mainly from the gene names, not from the expression values.

Our fourth contribution is to explain why LLMs fail in each task.
Takeaway 3 shows which input LLMs use, but not which questions they miss.
We therefore compare, in each task, the questions that LLMs answer correctly with those that they miss.
The difference is the same in every task.
LLMs answer correctly when the pattern of the shown genes follows the textbook, and they miss the answer when the measured cells depart from it.
In cell--cell interaction, for example, LLMs find the cells that respond directly to a signal, because these cells carry its receptor, but they miss the cells that lack the receptor and respond only to secondary signals released by the direct responders.
In perturbation, they recognize which gene was knocked down from its known function, but they predict nearly the same response to a knockdown in two cell lines, whereas the measured responses differ.
From this comparison, our \emph{takeaway 4} is that LLMs do well when textbook knowledge of the shown genes gives the answer, but poorly when the answer depends on the measured state of the cells.
This limit takes a different form in each task, and we analyze each task in turn (\cref{sec:tasks}).

These results suggest how LLMs can be used in single-cell studies today.
When labeled data are scarce, an LLM can supply knowledge that would otherwise require hundreds of labeled examples.
When the answer depends on the measured state of the cells, a model trained on the data remains the better choice.
The results also point to the potential of LLMs beyond recall.
Labeled examples in the prompt already bring the strongest LLM closer to a trained model.
The next step is therefore to enhance the ability of LLMs and agents to combine knowledge from the literature with the measured data of the cells.
CellExam is meant to track this progress.
We release the questions, the answers of all models, and the pipeline that builds the questions from the data.
Developers of LLMs and agents can thus measure their progress in single-cell analysis against a common yardstick, and researchers can extend CellExam to new datasets with the same pipeline.

\section{CellExam}\label{sec:benchmark}

CellExam tests whether an LLM can read measured cells. Each question shows the expression of a group of cells as text and asks the model to choose among fixed options. The answer comes from a measurement, such as the labels of an expert-annotated atlas, the measured response to a cytokine or a perturbation, the domains drawn by pathologists, or the observed fate of a clone. 

\subsection{Construction}\label{sec:construction}

\paragraph{Data.}
CellExam draws on 18 public datasets, which cover five kinds of single-cell analysis (\cref{fig:overview}a). In cell annotation, we use five human cell atlases of the lung, kidney, blood, gut, and brain, and we keep the cells of healthy donors~\citep{sikkema2023,lake2023,gong2025,oliver2024,lee2026}. In cell--cell interaction, we use the Immune Dictionary, in which mice were injected with one of 86 cytokines or with PBS, and the cells of their draining lymph nodes were profiled 4\,h later~\citep{cui2024}. In perturbation, we use eight screens of human cell lines. Four screens silence single genes by CRISPR interference (CRISPRi)~\citep{replogle2022,nadig2025}, three screens treat cells with drugs~\citep{srivatsan2020}, and one screen activates single genes and gene pairs by CRISPR activation (CRISPRa) in K562 cells~\citep{norman2019}. In microenvironment, we use two spatial transcriptomics datasets, which image whole sections of the human colon and lymph node at single-cell resolution, and the colon sections carry domains drawn by pathologists~\citep{crowell2025,bruker2024}. In lineage, we use two lineage-tracing datasets, which follow barcoded clones of mouse blood progenitors and of mouse fibroblasts during reprogramming~\citep{weinreb2020,biddy2018}. \Cref{sec:datasets} describes each dataset, with its assay, its numbers of cells and genes, and its samples, such as donors, mice, or sequencing batches.

\paragraph{Prompt construction.}
\Cref{fig:overview}b shows one question of cell annotation. A cluster of 81,139 cells from the gut atlas is summarized by its 30 most raised genes, such as \emph{CCL5} and \emph{KLRB1}, and the model chooses the cell type of the cluster among the seven coarse types of the atlas. The atlas labels most of these cells as T and NK cells. Every question in CellExam is built in the same way. Each prompt has five parts, namely the task, the dataset, the genes, the answer options, and the reply format. The task part states the question in plain words, and the dataset part names the tissue and the assay. The gene part summarizes a group of measured cells. We average the expression of the group and list the genes that are raised most over a reference, each with its fold. The option part lists the candidate answers, and the reply part asks for one option in a fixed JSON format. The tasks differ mainly in the group of cells and the reference. The group is a cluster in cell annotation, a cell type at rest in cell--cell interaction, the cells of one perturbation, a tissue window or patch in microenvironment, and the early cells of a clone in lineage. The reference is the average cell of the dataset in most tasks and the control cells in perturbation. Cell annotation prompts also give a short description of each gene~\citep{kishore2020,alliance2024}. No prompt contains the dataset's label for the group. \Cref{sec:prompts} shows an example prompt of each subtask.

\paragraph{Tasks.}
The questions form five tasks with two to four subtasks each (\cref{fig:overview}c). \emph{(1) Cell annotation} follows how biologists name cell types, from coarse types to subtypes. We cluster the cells of half of the donors of each atlas by expression alone, three times in a row, which gives three nested levels. At Level~1, the options are the coarse labels of the atlas. From Level~2 on, the options are the subtypes of the model's own answer one level up, so an early error carries down the chain. The score is the share of the cluster's cells whose atlas label is the answer. \emph{(2) Cell--cell interaction} uses measured responses instead of the ligand and receptor expression from which most methods infer signals~\citep{jin2025}. In the Immune Dictionary, the authors counted the genes that each cytokine changed in each of 14 immune cell types against PBS~\citep{cui2024}. Receiver prediction (Signal $\rightarrow$ cells) names a cytokine and asks which of five resting cell types changed most. Signal prediction (Cell $\rightarrow$ signal) shows one resting cell type and asks which of five cytokines changed it most. The true answer changed at least 50 genes and at least three times as many genes as any other option. \emph{(3) Perturbation} uses the perturbations that changed more genes than the same number of control cells, and it splits the cells of each perturbation into two halves. Response prediction (Pert.\ $\rightarrow$ genes) gives the perturbation and its function class and asks for 10 increased and 10 decreased genes among 100 candidates, which are the 20 genes that changed most in one half and 80 matched distractors (wrong options). Perturbation identification (Genes $\rightarrow$ pert.) shows the response in the other half and asks which of five perturbations from the same cell line caused it. \emph{(4) Microenvironment} asks for the tissue context of neighboring cells. Domain recognition shows the 80 cells nearest to a point of the colon and asks for the domain that pathologists drew there, namely normal mucosa, adenoma, or carcinoma. Patch recognition shows a cell with about 40 neighbors and asks for its niche, which is defined by the mix of cell types around it~\citep{crowell2025}. Each place is shown both as a list of cells and as their average. \emph{(5) Lineage} uses barcoded clones, whose early and late cells can be linked. Clone fate prediction shows the day-2 cells of a mouse blood progenitor clone and asks which of ten mature cell types the clone will mostly produce~\citep{weinreb2020}. Reprogramming prediction shows the early cells of a fibroblast lineage and asks whether the lineage will become induced endoderm progenitors~\citep{biddy2018}. The truth is the most common fate of the clone's later cells.

Two controls keep the answers out of reach of shortcuts. First, no prompt shows the dataset's label, and every baseline and every in-context example comes from other donors, perturbations, cytokines, sections, or clones than the question it answers. Second, the distractors resemble the answer in simple features, so these features alone give the answer far less often. In cell--cell interaction, for example, some cell types respond to many cytokines, and some cytokines change many cell types. With random distractors, always picking the most responsive option would already answer 60\% and 67\% of the two kinds of questions. We therefore draw distractors that respond as widely as the answer, which lowers this rule to 38\% and 44\% (\cref{fig:cci}b). \Cref{sec:tasks-metrics} describes each task in detail.

\subsection{Statistics}\label{sec:statistics}

\paragraph{Question counts.}
CellExam contains 6,803 questions in five tasks and 13 subtasks (\cref{fig:overview}d). Cell annotation has the most questions (2,638), because it asks every atlas at three levels, with 85 clusters at Level~1, 610 at Level~2, and 1,943 at Level~3. Microenvironment has 1,800 questions, because each of 900 places is asked in two forms, once as a list of its cells with their genes and once as the average of these cells. Domain recognition asks 300 colon windows, and patch recognition asks 320 colon patches and 280 lymph node patches. Perturbation has 1,618 questions in four subtasks. Response prediction and perturbation identification are each asked for 680 single perturbations, namely 400 CRISPRi knockdowns, 208 drugs, and 72 CRISPRa single genes, and for 129 CRISPRa gene pairs. Lineage has 525 questions, with 375 for clone fate prediction and 150 for reprogramming prediction. Cell--cell interaction has the fewest questions (222), with 83 for receiver prediction and 139 for signal prediction. \Cref{tab:results} and all averages use the 400 CRISPRi questions of each direction, and \cref{fig:perturbation}b shows the 208 drug and 72 CRISPRa single-gene questions for each screen.

\paragraph{Prompt properties.}
The prompts differ in length between tasks (\cref{fig:overview}e, top). Cell annotation prompts are about 2,000 tokens long, because each of the 30 genes carries a short description. Perturbation and lineage prompts are shorter, at about 500 to 800 tokens. Cell--cell interaction and microenvironment each show two peaks, one for each kind of prompt. A receiver prediction prompt shows five cell types and needs about 2,000 tokens, whereas a signal prediction prompt shows one cell type and needs about 600. In microenvironment, the averaged form needs about 600 tokens, and the list of cells needs up to about 8,000. The number of cells behind a question also differs between tasks (\cref{fig:overview}e, bottom). A cell annotation cluster holds from 50 to more than 200,000 cells, so this task spans more than three orders of magnitude. A cell--cell interaction question summarizes the resting cells of the cell types it shows, from about 20 to 3,000 cells. A perturbation question summarizes a median of 150 cells, and a microenvironment question summarizes about 40 or 80 neighboring cells. A lineage question rests on the few early cells of a clone, often on a single cell. The number of answer options also differs between tasks (\cref{fig:options}). Most subtasks offer 2 to 10 options, such as five cell types in receiver prediction and two outcomes in reprogramming prediction. Cell annotation offers up to 13 subtypes, and response prediction asks for 20 of 100 candidate genes. These numbers set the score of a random answer, from 0.50 in reprogramming prediction to 0.01 at Level~3 of cell annotation.

\subsection{Evaluation}\label{sec:evaluation}

\paragraph{Metrics.}
Each subtask keeps its native metric. Cell annotation uses accuracy over cells, so an answer scores the share of the cluster's cells whose atlas label it names. Cell--cell interaction, perturbation identification, microenvironment, and lineage use accuracy, the share of questions that the model answers correctly. Response prediction uses hit@10, the share of the 10 true increases and the 10 true decreases that the model names. We also give every subtask two references. The random baseline is the expected score of a random answer, and it marks the floor. The upper bound shows what the measurement itself allows. 
It comes from an oracle that picks the best option at every level in cell annotation, from replicate mice in cell--cell interaction, from an independent half of the same cells in perturbation, from a model that sees the true cell-type mix of each place in microenvironment, and from the other half of each clone's later cells in lineage. In cell--cell interaction, replicate mice exist for 34 of the 83 and 80 of the 139 questions, and the upper bound comes from these questions.
To compare tasks, we rescale each score as $(\text{score} - \text{random}) / (\text{upper bound} - \text{random})$, so that 0 is random and 1 is the upper bound (\cref{fig:overview}f). \Cref{sec:metrics} defines each metric.

\paragraph{Models.}
We evaluate ten LLMs and two single-cell foundation models. The LLMs receive no training data and answer zero-shot unless stated otherwise. The six closed LLMs are three Claude models, Opus 5.5, Sonnet 5.5, and Haiku 5.5~\citep{anthropic2026haiku55,anthropic2026opus55,anthropic2026sonnet55}, and three GPT models, GPT-6.2 Astra, GPT-6.2 Sol, and GPT-6 Luna~\citep{openai2026gpt6,openai2026gpt62}. The four open-weight LLMs are gpt-oss-120b~\citep{openai2025gptoss}, Qwen3.5 9B and 4B~\citep{qwen2026qwen35}, and Gemma-2 27B~\citep{gemma2024}. The two single-cell foundation models learn mainly from cells rather than from text. scGPT is a transformer pretrained on more than 33 million human cells, and it embeds each cell and each gene~\citep{cui2024scgpt}. We train simple read-outs on these embeddings with the training data of the linear models below. C2S-Scale is a family of LLMs trained on more than one billion tokens of cells written as ranked lists of gene names, biological text, and metadata~\citep{rizvi2025}. We use its largest model, which builds on Gemma-2 27B, and give it the same prompts as the LLMs.

We also train two linear models as references. The questions use only part of each dataset, and the remaining data train the linear models. These data include the other half of the donors of each atlas (cell annotation), the responses to other cytokines or of other cell types (cell--cell interaction), the perturbations that are not asked (perturbation), other sections or the other half of a section (microenvironment), and other clones (lineage). The linear models never see the question itself. The first linear model reads all measured genes, by default through their top 50 principal components, and it shows what a simple model learns from data of the same kind. The second linear model sees only the genes shown in the prompt, which is the same information that the LLMs receive. \Cref{sec:models} describes each model, including the references. We run every model three times and report the mean of the three runs.

\section{Main Results}\label{sec:takeaways}

Four findings hold across the five tasks. Each subsection below states one finding with its evidence. \cref{sec:tasks} gives the analyses of each task.

\subsection{LLMs exceed random selection but trail a trained linear model}\label{sec:t1}

\paragraph{Overall.}
We first compare zero-shot LLMs with a random answer, a trained linear model, and the upper bound (\cref{fig:overview}f,g; \cref{tab:results}). The best LLM exceeds random in all five tasks. Averaged over the tasks, Opus 5.5 scores 0.55 and GPT-6.2 Astra scores 0.53, compared with 0.19 for random, 0.63 for the linear model, and 0.82 for the upper bound. The linear model is ahead of every LLM in 9 of the 13 subtasks. Within a model family, the scores fall from Opus to Sonnet to Haiku (0.55, 0.49, and 0.47) and from Qwen3.5 9B to 4B (0.38 and 0.35), showing that a stronger general model also knows more about cells. Because the datasets are public, an LLM may also have memorized their results. Naming the source study in the prompt, however, changes the average score of Opus, Sonnet, and Haiku by less than 0.01 (\cref{fig:memorization}), so naming the source study does not raise the scores. LLMs thus carry useful biological knowledge in every task, but a trained linear model is better in most subtasks.

\paragraph{Split by task.}
The distance to the linear model differs between tasks. We follow the two strongest LLMs, Opus and Astra, and give their scores in this order. In cell annotation, both name the coarse types as well as the linear model (0.97 and 0.97, against 0.98 at Level~1), but they fall behind at finer levels (0.55 and 0.53, against 0.77 at Level~3). In cell--cell interaction, both trail the linear model in receiver prediction (0.55 and 0.52, against 0.66). In signal prediction, Opus scores slightly above the linear model, whereas Astra trails it (0.65 and 0.44, against 0.60). In perturbation, the direction matters. Both trail the linear model in response prediction (0.26 and 0.27, against 0.42). In perturbation identification, Opus trails the linear model and Astra is slightly above it for single perturbations (0.36 and 0.41, against 0.39), and both are ahead for gene pairs (0.28 and 0.30, against 0.25). In microenvironment, with both prompt forms pooled, both come close to the linear model in domain recognition (0.62 and 0.63, against 0.66), but not in patch recognition (0.55 and 0.58, against 0.76). In lineage, both trail it in clone fate prediction (0.36 and 0.43, against 0.61). In reprogramming prediction, Opus scores slightly above it and Astra is level with it (0.63 and 0.59, against 0.59). LLMs thus come close to a trained model on broad distinctions, such as coarse cell types and tissue domains, and fall behind on fine distinctions and on responses that must be measured.

\begin{table}[!tbp]
\caption{\textbf{Performance of zero-shot LLMs and trained baselines on the 13 subtasks of five single-cell tasks.} Linear and scGPT are trained on other data from the same experiment; the LLMs see only the prompt. $^{\dagger}$All measured genes; $^{\ddagger}$the prompt's genes only. Bold, best of Linear$^{\dagger}$ and the LLMs (scGPT and Linear$^{\ddagger}$ not ranked); underlined, best LLM where Linear$^{\dagger}$ is best. Scores in \%; $\pm$, s.d.\ over three runs. Acc., top-1 accuracy; Hit@10, mean hit@10 of the predicted increased and decreased genes. Response and Identification are scored on the 400 CRISPRi questions; drugs and CRISPRa single genes are in \cref{fig:perturbation}b. Microenvironment scores pool the two prompt forms, a list of cells and their averaged expression.}
\label{tab:results}
\vskip 0.05in
\centering\scriptsize\setlength{\tabcolsep}{2.4pt}
\resizebox{\textwidth}{!}{\begin{tabular}{@{}llrrrrr@{\hspace{4\tabcolsep}}rrrrrr@{\hspace{4\tabcolsep}}rrrrr@{\hspace{4\tabcolsep}}r@{}}
\toprule
 & & & \multicolumn{4}{c}{Baselines} & \multicolumn{6}{c}{Closed LLMs} & \multicolumn{5}{c}{Open-weight LLMs} & \\
\cmidrule(lr){4-7}\cmidrule(lr){8-13}\cmidrule(lr){14-18}
Subtask & Metric & $n$ & Random & Linear$^{\dagger}$ & Linear$^{\ddagger}$ & scGPT$^{\dagger}$ & \begin{tabular}[b]{@{}r@{}}Opus\\5.5\end{tabular} & \begin{tabular}[b]{@{}r@{}}Sonnet\\5.5\end{tabular} & \begin{tabular}[b]{@{}r@{}}Haiku\\5.5\end{tabular} & \begin{tabular}[b]{@{}r@{}}GPT-6.2\\Astra\end{tabular} & \begin{tabular}[b]{@{}r@{}}GPT-6.2\\Sol\end{tabular} & \begin{tabular}[b]{@{}r@{}}GPT-6\\Luna\end{tabular} & \begin{tabular}[b]{@{}r@{}}gpt-oss\\120b\end{tabular} & \begin{tabular}[b]{@{}r@{}}Qwen\\3.5 9B\end{tabular} & \begin{tabular}[b]{@{}r@{}}Qwen\\3.5 4B\end{tabular} & \begin{tabular}[b]{@{}r@{}}Gemma-2\\27B\end{tabular} & \begin{tabular}[b]{@{}r@{}}C2S-Scale\\27B\end{tabular} & \begin{tabular}[b]{@{}r@{}}Upper\\bound\end{tabular} \\
\midrule
\multicolumn{19}{@{}l}{\textbf{Cell annotation}} \\
\quad Level 1 & Acc. & 85 & 16.6 & \textbf{97.7}$_{\pm 0.0}$ & 97.7$_{\pm 0.0}$ & 97.7$_{\pm 0.0}$ & 96.9$_{\pm 0.7}$ & 96.9$_{\pm 0.7}$ & 93.4$_{\pm 0.9}$ & \underline{97.0}$_{\pm 0.7}$ & 96.6$_{\pm 0.0}$ & 95.0$_{\pm 0.7}$ & 94.3$_{\pm 1.2}$ & 85.7$_{\pm 0.8}$ & 80.8$_{\pm 2.2}$ & 64.3$_{\pm 0.6}$ & 57.3$_{\pm 0.7}$ & 97.7 \\
\quad Level 2 & Acc. & 610 & 4.6 & \textbf{90.6}$_{\pm 0.1}$ & 88.9$_{\pm 0.0}$ & 90.3$_{\pm 0.1}$ & \underline{77.2}$_{\pm 0.5}$ & 74.5$_{\pm 0.7}$ & 67.6$_{\pm 0.8}$ & 75.9$_{\pm 0.3}$ & 75.6$_{\pm 0.4}$ & 69.8$_{\pm 1.5}$ & 69.0$_{\pm 0.4}$ & 57.7$_{\pm 2.2}$ & 51.1$_{\pm 1.0}$ & 35.6$_{\pm 0.3}$ & 24.1$_{\pm 0.3}$ & 91.4 \\
\quad Level 3 & Acc. & 1,943 & 1.2 & \textbf{77.5}$_{\pm 0.0}$ & 74.5$_{\pm 0.0}$ & 76.3$_{\pm 0.2}$ & \underline{54.8}$_{\pm 0.5}$ & 52.8$_{\pm 0.3}$ & 44.0$_{\pm 1.8}$ & 53.1$_{\pm 0.7}$ & 51.7$_{\pm 0.3}$ & 46.3$_{\pm 1.2}$ & 45.3$_{\pm 0.4}$ & 33.8$_{\pm 0.9}$ & 29.3$_{\pm 0.4}$ & 18.2$_{\pm 0.0}$ & 15.9$_{\pm 0.1}$ & 81.3 \\
\midrule
\multicolumn{19}{@{}l}{\textbf{Cell-cell interaction}} \\
\quad Receiver & Acc. & 83 & 20.0 & \textbf{66.3}$_{\pm 0.0}$ & 51.2$_{\pm 0.0}$ & 50.2$_{\pm 0.7}$ & \underline{54.6}$_{\pm 2.5}$ & 48.2$_{\pm 1.2}$ & 43.4$_{\pm 2.1}$ & 52.2$_{\pm 1.4}$ & 49.4$_{\pm 3.2}$ & 51.4$_{\pm 2.5}$ & 45.4$_{\pm 1.4}$ & 36.5$_{\pm 1.8}$ & 30.1$_{\pm 3.2}$ & 8.4$_{\pm 0.0}$ & 8.4$_{\pm 0.0}$ & 70.6 \\
\quad Signal & Acc. & 139 & 20.0 & 59.7$_{\pm 0.0}$ & 44.2$_{\pm 0.0}$ & 56.6$_{\pm 0.4}$ & \textbf{65.5}$_{\pm 0.7}$ & 44.4$_{\pm 2.2}$ & 45.1$_{\pm 4.2}$ & 43.9$_{\pm 1.9}$ & 42.2$_{\pm 0.8}$ & 48.9$_{\pm 1.9}$ & 45.3$_{\pm 0.7}$ & 36.0$_{\pm 1.9}$ & 30.7$_{\pm 2.1}$ & 25.4$_{\pm 0.4}$ & 12.7$_{\pm 0.4}$ & 85.4 \\
\midrule
\multicolumn{19}{@{}l}{\textbf{Perturbation}} \\
\quad Response & Hit@10 & 400 & 10.0 & \textbf{42.1}$_{\pm 0.2}$ & 42.1$_{\pm 0.2}$ & 43.3$_{\pm 0.3}$ & 26.4$_{\pm 0.3}$ & 22.7$_{\pm 0.2}$ & 20.8$_{\pm 0.3}$ & \underline{27.4}$_{\pm 0.4}$ & 23.7$_{\pm 0.2}$ & 20.4$_{\pm 0.4}$ & 19.3$_{\pm 0.2}$ & 15.8$_{\pm 0.2}$ & 14.2$_{\pm 0.5}$ & 8.8$_{\pm 0.0}$ & 5.5$_{\pm 0.1}$ & 66.6 \\
\quad Identification & Acc. & 400 & 20.0 & 39.0$_{\pm 0.8}$ & 40.4$_{\pm 1.1}$ & 42.1$_{\pm 0.5}$ & 35.9$_{\pm 0.5}$ & 29.4$_{\pm 0.8}$ & 28.3$_{\pm 2.1}$ & \textbf{40.9}$_{\pm 0.6}$ & 40.0$_{\pm 0.4}$ & 31.5$_{\pm 1.5}$ & 27.1$_{\pm 2.4}$ & 24.4$_{\pm 1.9}$ & 19.2$_{\pm 1.6}$ & 20.8$_{\pm 0.3}$ & 15.7$_{\pm 0.1}$ & 86.0 \\
\quad Response, pairs & Hit@10 & 129 & 10.0 & \textbf{33.7}$_{\pm 0.9}$ & 33.7$_{\pm 0.9}$ & 35.0$_{\pm 0.2}$ & \underline{28.4}$_{\pm 0.6}$ & 25.7$_{\pm 0.3}$ & 22.4$_{\pm 0.7}$ & 27.3$_{\pm 0.8}$ & 25.3$_{\pm 0.4}$ & 23.5$_{\pm 0.5}$ & 17.3$_{\pm 0.3}$ & 9.2$_{\pm 0.2}$ & 8.2$_{\pm 0.8}$ & 9.0$_{\pm 0.1}$ & 7.4$_{\pm 0.2}$ & 76.0 \\
\quad Identification, pairs & Acc. & 129 & 20.0 & 24.8$_{\pm 0.8}$ & 26.9$_{\pm 0.9}$ & 26.1$_{\pm 0.4}$ & 28.4$_{\pm 0.4}$ & 23.5$_{\pm 1.2}$ & 26.9$_{\pm 0.4}$ & \textbf{30.5}$_{\pm 1.2}$ & 30.0$_{\pm 2.2}$ & 27.6$_{\pm 1.8}$ & 28.7$_{\pm 2.1}$ & 18.1$_{\pm 2.4}$ & 20.4$_{\pm 2.4}$ & 18.3$_{\pm 0.4}$ & 0.0$_{\pm 0.0}$ & 98.4 \\
\midrule
\multicolumn{19}{@{}l}{\textbf{Microenvironment}} \\
\quad Domain & Acc. & 600 & 33.3 & \textbf{66.2}$_{\pm 1.7}$ & 65.4$_{\pm 0.5}$ & 62.3$_{\pm 2.3}$ & 61.8$_{\pm 0.7}$ & 57.4$_{\pm 0.7}$ & 53.8$_{\pm 0.9}$ & \underline{62.6}$_{\pm 0.3}$ & 59.9$_{\pm 1.2}$ & 55.2$_{\pm 0.9}$ & 48.5$_{\pm 0.8}$ & 38.2$_{\pm 1.9}$ & 38.1$_{\pm 0.9}$ & 39.6$_{\pm 0.4}$ & 37.9$_{\pm 0.1}$ & 74.5 \\
\quad Patch & Acc. & 1,200 & 13.3 & \textbf{75.7}$_{\pm 1.0}$ & 67.1$_{\pm 0.8}$ & 75.6$_{\pm 2.7}$ & 55.2$_{\pm 0.2}$ & 49.6$_{\pm 0.2}$ & 50.4$_{\pm 0.7}$ & \underline{57.7}$_{\pm 0.0}$ & 55.3$_{\pm 0.6}$ & 47.2$_{\pm 0.3}$ & 48.2$_{\pm 0.4}$ & 40.5$_{\pm 0.7}$ & 37.6$_{\pm 1.1}$ & 22.9$_{\pm 0.3}$ & 22.3$_{\pm 0.2}$ & 82.1 \\
\midrule
\multicolumn{19}{@{}l}{\textbf{Lineage}} \\
\quad Clone fate & Acc. & 375 & 10.0 & \textbf{60.5}$_{\pm 1.1}$ & 58.6$_{\pm 1.1}$ & 53.3$_{\pm 1.9}$ & 36.2$_{\pm 1.0}$ & 32.6$_{\pm 0.4}$ & 35.6$_{\pm 1.5}$ & \underline{43.0}$_{\pm 1.2}$ & 34.9$_{\pm 0.5}$ & 33.9$_{\pm 2.3}$ & 27.7$_{\pm 0.7}$ & 23.4$_{\pm 0.4}$ & 24.6$_{\pm 1.3}$ & 25.0$_{\pm 0.4}$ & 24.7$_{\pm 0.3}$ & 92.8 \\
\quad Reprogramming & Acc. & 150 & 50.0 & 59.1$_{\pm 3.3}$ & 58.9$_{\pm 5.8}$ & 57.8$_{\pm 5.4}$ & \textbf{62.9}$_{\pm 1.7}$ & 54.7$_{\pm 1.3}$ & 59.1$_{\pm 2.5}$ & 58.7$_{\pm 0.0}$ & 58.0$_{\pm 2.0}$ & 56.9$_{\pm 1.7}$ & 54.0$_{\pm 1.8}$ & 52.0$_{\pm 3.5}$ & 52.2$_{\pm 1.5}$ & 51.8$_{\pm 0.8}$ & 53.1$_{\pm 0.4}$ & 72.7 \\
\midrule
\textbf{Average of five tasks} & & & 19.2 & \textbf{63.5} & 59.1 & 60.5 & \underline{54.8} & 48.7 & 47.3 & 53.2 & 50.8 & 48.6 & 45.4 & 37.8 & 35.2 & 28.0 & 23.8 & 82.2 \\
\bottomrule
\end{tabular}}
\vskip -0.1in
\end{table}

\subsection{LLM knowledge is worth a few to hundreds of labeled examples}\label{sec:t2}

\begin{figure}[!t]
  \centering
  \includegraphics[width=\textwidth]{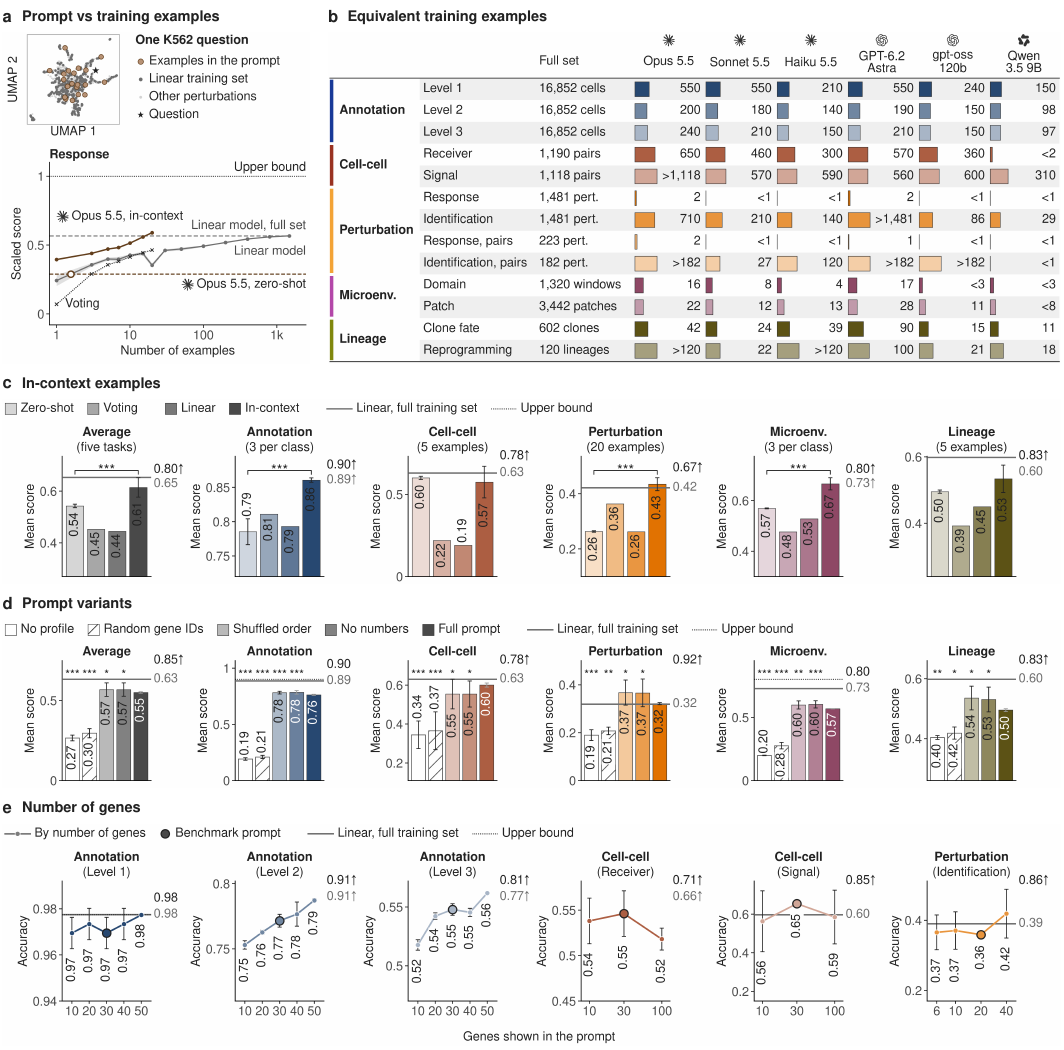}
  \caption{\textbf{Zero-shot LLM knowledge measured in labeled examples, and the effect of prompt content.} \textbf{a}, Response prediction: a linear model against its number of training perturbations, Opus 5.5 zero-shot and with $k$ examples in the prompt, and voting over those examples; open circle, the linear model matches Opus 5.5 zero-shot at about 2 training perturbations; dashed line, the linear model with its full training set. Top, UMAP of the K562 training perturbations for one question: the 20 examples in its prompt and a random draw of 380 training perturbations for the linear model. Scaled score: 0, random; 1, upper bound. \textbf{b}, Training examples the linear model needs to match each LLM (bar, log scale from one example to the full set; $>$, not reached with the full set; $<$, below the smallest size); at cell annotation Level 1, Opus 5.5 scores within 0.01 of the upper bound, so its count marks where the linear curve saturates. \textbf{c}, Opus 5.5 with examples in the prompt, against voting and a linear model fitted on the same examples. \textbf{d}, Opus 5.5 with the full prompt and four variants. \textbf{e}, Opus 5.5 with different numbers of genes in the prompt. Training pairs, cell type--cytokine pairs; in the row names, pairs means CRISPRa gene pairs. In c--e, $\uparrow$ marks a line above the plotted range. Error bars in c--e, s.d.\ over three runs. Gray band in a, $\pm$ s.e.\ over five random draws of the training set. Stars, paired bootstrap; * $p<0.05$, ** $p<0.01$, *** $p<0.001$.}
  \label{fig:learning}
\end{figure}

\paragraph{Zero-shot knowledge.}
A linear model learns from labeled data, whereas an LLM answers from prior knowledge. To compare the two, we train the linear model on a growing number of labeled examples until it matches the LLM (\cref{fig:learning}a,b; all curves in \cref{fig:curves}). We call this number the equivalent training examples (\cref{sec:equivalent}). For Opus, the number is largest in perturbation identification, with about 710 perturbations, and in receiver prediction, with about 650 pairs of a cell type and a cytokine. Cell annotation follows, with about 200 cells at Level~2 and 240 at Level~3. Tens of examples are enough to match Opus in domain recognition (16), patch recognition (22), and clone fate prediction (42). Response prediction is the other extreme, because about two perturbations are enough. With so few examples, the linear model gives the same answer for every perturbation, namely the average response of its training perturbations. Opus scores no higher than this constant answer. In contrast, the linear model does not exceed Opus in signal prediction, perturbation identification for gene pairs, and reprogramming prediction, even with its full training set. Astra gives numbers within a factor of about two of Opus. The linear model never reaches Astra in perturbation identification, but it reaches Astra in signal prediction (about 560 pairs) and reprogramming prediction (about 100 lineages). Smaller models carry less knowledge. Qwen3.5 9B, for example, is worth about 100 cells at Levels~2 and~3 and fewer than 10 windows or patches. LLM knowledge thus replaces hundreds of labels in some subtasks and almost none in others.

\paragraph{In-context examples.}
We then give Opus labeled examples in the prompt (\cref{fig:learning}c; \cref{sec:incontext}). The examples raise its average score over these subtasks from 0.54 to 0.61. The gain is largest in response prediction, where 20 random examples raise the score from 0.26 to 0.43, slightly above the linear model with its full training set (0.42; \cref{fig:learning}a). Cell annotation (gene names and folds only) and microenvironment (averaged form) also improve (0.79 to 0.86, and 0.57 to 0.67). In lineage, the examples help clone fate prediction (0.36 to 0.48) but not reprogramming prediction (0.63 to 0.59), and cell--cell interaction changes little. We also compare Opus with two simple methods that use only the same examples. The first method, voting, copies the answer of the most similar example or the most frequent answer. The second method is a linear model trained on these examples alone. They score 0.45 and 0.44 on average, both below Opus. A linear model with its full training set scores 0.65 on the same subtasks and stays ahead in four of the five tasks, although only slightly in cell annotation (0.89 against 0.86). In response prediction, Opus with examples is level with it (0.43 against 0.42). With few labels, an LLM thus adds its knowledge to the examples and scores higher than methods that see only the examples. With many labels, the trained model is still ahead in most tasks.

\subsection{LLMs read gene names, not expression values}\label{sec:t3}

\paragraph{Prompt variants.}
LLMs answer from the names of the genes rather than from their expression values. To show this, we change one part of the prompt at a time for Opus (\cref{fig:learning}d; \cref{sec:variants}). Removing the expression values or shuffling the gene order changes the average score only slightly (0.57 in both cases, against 0.55 for the full prompt). Replacing every gene name with a random identifier, however, lowers the score to 0.30, close to the score of a prompt without any genes (0.27). The loss is largest in cell annotation, where the score drops by 0.45 to 0.62 at the three levels. It is smaller in receiver prediction (0.55 to 0.31), signal prediction (0.65 to 0.42), and lineage (0.50 to 0.42). These scores stay above random even without any genes, so the answer options already help. The gene names thus carry most of the information that an LLM uses.

\paragraph{Number of genes.}
We then vary the number of genes in the prompt (\cref{fig:learning}e). The score of Opus rises up to the number of genes in the benchmark prompt and then changes little in most subtasks. At Level~3 of cell annotation, it rises from 0.52 with 10 genes to 0.55 with 30, and 50 genes add only 0.01. In perturbation identification, it stays at 0.36 to 0.37 from 6 to 20 genes and rises to 0.42 with 40 genes. In cell--cell interaction, 100 genes are no better than 30 (0.52 against 0.55 in receiver prediction, and 0.59 against 0.65 in signal prediction). Twenty to thirty genes are thus enough for an LLM in most subtasks.

\subsection{LLMs answer from textbook knowledge, not from the measured cells}\label{sec:t4}

LLMs read gene names, so they can recall what the literature reports about these genes, but they cannot see the state of the particular cells. This limit appears in every task (\cref{sec:tasks}). In cell annotation, LLMs name coarse cell types well, whereas their knowledge of finer types differs between atlases (\cref{sec:annotation}). In cell--cell interaction, they find the cells that carry the receptor of a signal, but they miss most responses that other cells relay (in receiver prediction, Opus answers 0.76 of the direct questions and 0.41 of the relayed ones; \cref{sec:cci}). In perturbation, the function of each gene helps them to recognize a knockdown among five options. They are worse at predicting the response, which depends on the cell line. The genes that they predict for one knockdown hardly change between two lines (overlap of 0.58 to 0.66), although the measured genes do (0.11; \cref{sec:perturbation}). In microenvironment, they recognize niches with distinctive genes, but they miss niches that differ only in the mix of common cells (\cref{sec:microenv}). In lineage, their calls between two common fates follow the textbook marker genes more often than the true fate (0.79 against 0.61 for Opus; \cref{sec:lineage}). LLMs are thus useful when existing knowledge gives the answer, and a trained model is needed when the answer depends on the measured cells.
\section{Results by Task}\label{sec:tasks}

The main results show one pattern across tasks. LLMs do well when existing knowledge gives the answer, and they fall short when the answer depends on the measured cells (\cref{sec:t4}). We now analyze each task to find the reasons for this pattern. For each task, we first compare the models. We then examine the wrong answers, and finally test remedies that add information to the prompt. \Cref{sec:analyses} gives the details of each analysis.

\begin{figure}[!tbp]
  \centering
  \includegraphics[width=\textwidth]{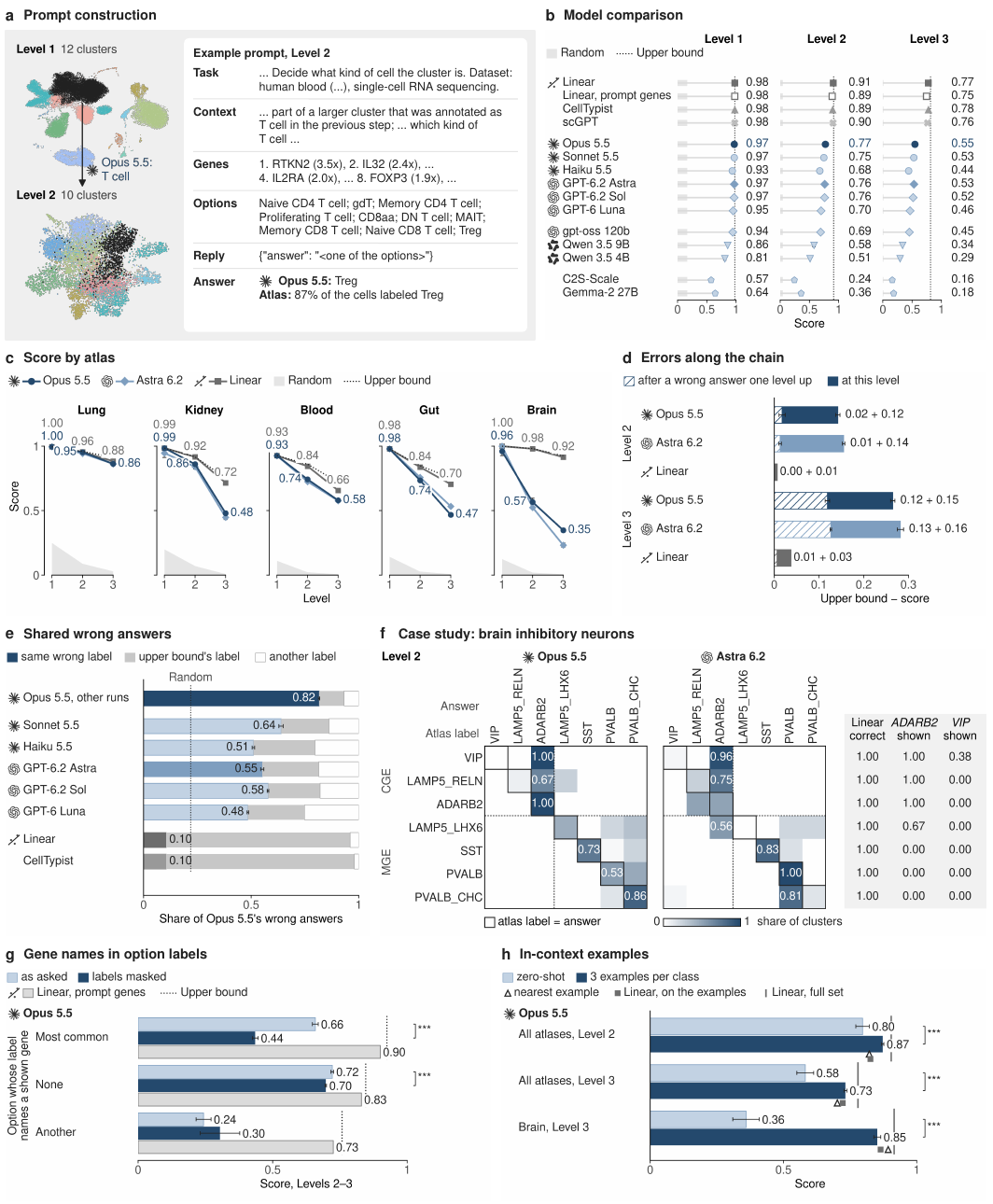}
  \caption{\textbf{Cell annotation along a chain of expression clusters.} \textbf{a}, Prompt construction for a blood T-cell cluster at Level 2 (shortened): clusters are re-clustered at each level, and the options are the subtypes of the model's answer one level up. \textbf{b}, Score at each level (share of the cluster's cells whose atlas label is the answer), mean over the five atlases (85, 610 and 1,943 questions); upper bound, an oracle choosing the best option at each level. \textbf{c}, Score in each atlas. \textbf{d}, Upper bound minus score at Levels 2 and 3, from questions after a wrong answer one level up (hatched) and the rest. \textbf{e}, Opus 5.5's wrong answers at Levels 2--3 (504--524 per run): share given the same label by its other runs and by other models. \textbf{f}, Brain inhibitory neurons at Level 2: answers by atlas label; card, Linear's accuracy and the share of clusters showing \emph{ADARB2} or \emph{VIP}. \textbf{g}, Score at Levels 2--3 by which option's label names a shown gene (132, 2,050 and 21 questions asked with both prompts), as asked and with those gene names replaced by neutral codes. \textbf{h}, Opus 5.5 zero-shot (gene names and folds only) and with three labeled examples per class from other donors. Error bars, s.d. over three runs. Stars, paired bootstrap over clusters, Holm-corrected; * $p<0.05$, ** $p<0.01$, *** $p<0.001$.}
  \label{fig:annotation}
\end{figure}

\subsection{Cell annotation: knowledge stops at atlas-specific depths}\label{sec:annotation}

Cell annotation asks for the type of a cluster at three levels (\cref{fig:annotation}a). LLMs match the trained models at the coarse level, but they fall behind as the types become finer (\cref{fig:annotation}b). At Level~1, Opus and Astra score 0.97, close to the upper bound and the linear model (0.98). At Level~3, they score 0.55 and 0.53, whereas the linear model scores 0.77, and CellTypist and scGPT score close to it. The depth at which LLM knowledge ends differs between the atlases (\cref{fig:annotation}c). At Level~3, Opus is almost as good as the linear model in lung (0.86 against 0.88), but it falls far behind in brain (0.35 against 0.92).

We next examine the wrong answers. At Level~2, nearly all of the lost score arises at the level itself, and at Level~3 more than half does, rather than from a wrong answer one level up (\cref{fig:annotation}d). The wrong answers are also not random. When Opus answers wrongly, its other runs give the same answer in 82\% of the cases, and the other closed LLMs do so in 48\% to 64\%, against 22\% for a random choice (\cref{fig:annotation}e). Gene names explain part of this agreement. In brain, Opus calls most VIP and LAMP5\_RELN clusters ADARB2, and all of their prompts list the gene \emph{ADARB2} (\cref{fig:annotation}f). This use of gene names is general. When the most common label of a cluster names a gene in the prompt, replacing the gene names in the option labels with neutral codes lowers the score of Opus from 0.66 to 0.44. When no label names such a gene, the score drops only slightly (0.72 to 0.70; \cref{fig:annotation}g). LLMs thus match gene names in the options with gene names in the prompt.

Labeled examples close much of the gap. With three examples per class, the score of Opus (gene names and folds only) rises from 0.80 to 0.87 at Level~2 and from 0.58 to 0.73 at Level~3, and in brain at Level~3 from 0.36 to 0.85 (\cref{fig:annotation}h). The examples carry this gain. Two simple methods that see only these examples, the nearest example and a linear model, do nearly as well (0.70 and 0.72 against 0.73 at Level~3). The linear model trained on all reference cells stays ahead. LLM knowledge thus covers coarse cell types in every atlas, its depth differs between atlases, and a few labeled cells are a simple remedy.

\begin{figure}[!tbp]
  \centering
  \includegraphics[width=\textwidth]{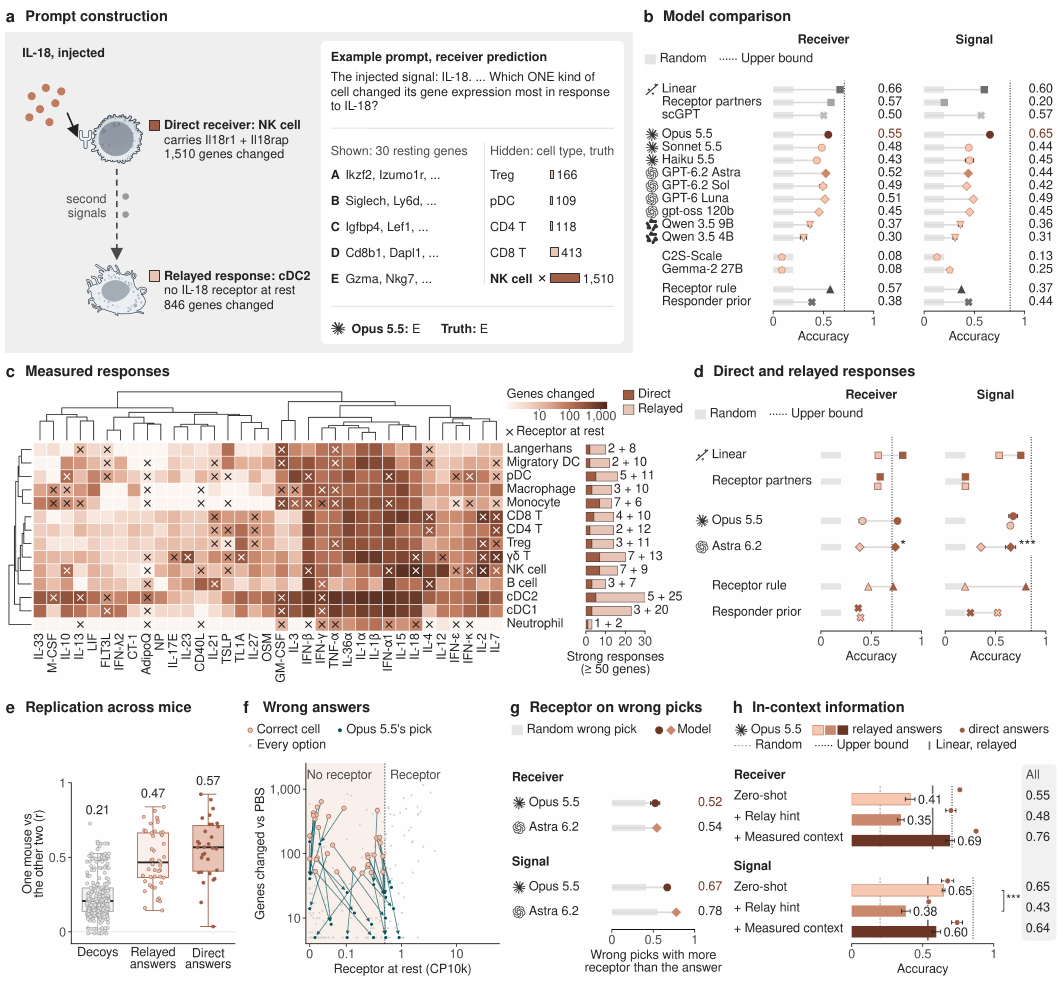}
  \caption{\textbf{Cell--cell interactions: cells that respond to an injected cytokine.} \textbf{a}, Prompt construction for a receiver prediction question (IL-18, shortened; 83 questions); the 139 signal prediction questions ask the reverse, which of five cytokines changed one cell type. Left, IL-18 reaches NK cells directly through its receptor and cDC2 by relay. \textbf{b}, Accuracy on both question sets; upper bound, agreement of held-out mice. \textbf{c}, Genes changed against PBS for 14 cell types and the 35 cytokines with a strong response ($\geq$50 genes); $\times$, receptor at rest; right, strong responses per cell type, direct or relayed. \textbf{d}, Accuracy when the true answer is a direct receiver (dark) or a relayed response (light). \textbf{e}, Agreement of one mouse with the other two (Pearson $r$) for decoy options and for relayed and direct true answers; box, interquartile range; line and number, median; whiskers, 1.5 times the interquartile range. \textbf{f}, Wrong answers of Opus 5.5 in one run on relayed receiver prediction questions: arrows from the true cell to the pick, by receptor at rest and genes changed; shaded, no receptor at rest. \textbf{g}, Share of wrong picks on relayed questions that carry more receptor than the true answer, against a random wrong pick. \textbf{h}, Opus 5.5 zero-shot, with a relay hint (one sentence that responses can be indirect) or with measured context (the options' responses to the other cytokines); bars, relayed answers; dots, direct answers; gray card, accuracy on all questions. Error bars, s.d. over three runs. Stars, bootstrap over cytokines or cell types, Holm-corrected; * $p<0.05$, ** $p<0.01$, *** $p<0.001$.}
  \label{fig:cci}
\end{figure}

\subsection{Cell--cell interaction: direct receivers found, relayed responses missed}\label{sec:cci}

In cell--cell interaction, LLMs trail the linear model in receiver prediction, and only Opus scores above it in signal prediction (\cref{fig:cci}a,b). In receiver prediction, Opus and Astra score 0.55 and 0.52, close to a simple rule that picks the cell type with the most receptor (0.57). In signal prediction, Astra scores 0.44, only slightly above the same rule (0.37), whereas Opus scores 0.65, above the linear model (0.60). The scores of most LLMs therefore suggest that they rely on receptors.

The measured responses explain this result. A cytokine first changes the cells that carry its receptor. These cells then release other signals, and these signals change cells that carry little or no receptor for the cytokine. We call the first kind of response direct and the second kind relayed. The heat map shows the number of changed genes for each cell type and cytokine (\cref{fig:cci}c, left). Many strong responses appear in cell types without the receptor. A receptor also does not guarantee a strong response, because only 27\% of the 201 pairs with a receptor respond strongly. The bars count the strong responses of each cell type (\cref{fig:cci}c, right). Of all 208 strong responses, 54 are direct and 154 are relayed. Relayed responses are the majority in 13 of the 14 cell types, and they reach 25 of 30 in cDC2 cells. Opus finds the direct receivers almost as well as the linear model (0.76 against 0.81), but it misses many relayed responses (0.41 against 0.57; \cref{fig:cci}d). In signal prediction, Astra shows the same gap (0.65 against 0.35), whereas Opus answers both kinds about equally well (0.68 and 0.65). The relayed responses are real, because they agree across mice almost as well as the direct ones (0.47 against 0.57; \cref{fig:cci}e).

The wrong answers of Opus follow the receptor. \Cref{fig:cci}f shows the 31 relayed questions of receiver prediction that Opus answers wrongly in one run. Each arrow runs from the correct cell type, which carries little receptor, to the cell type that Opus picks, and many picks carry more receptor. \Cref{fig:cci}g gives the share of such picks. In receiver prediction, 52\% of the wrong picks carry more receptor than the correct cell type, against 41\% for a random wrong pick. In signal prediction, the shares are 67\% and 41\%. Astra shows the same pattern.
A general hint does not help. In receiver prediction, with one sentence stating that tissue responses are often indirect, Opus scores 0.48, below its zero-shot 0.55. Measured data help in receiver prediction. When the prompt also shows the responses of the five options to other cytokines, the score rises to 0.76, and on relayed questions it rises from 0.41 to 0.69. In signal prediction, neither helps (0.43 and 0.64, against 0.65; \cref{fig:cci}h). LLMs thus know receptors from the literature, and in receiver prediction they need measured responses to find the relayed cells.

\begin{figure}[!tbp]
  \centering
  \includegraphics[width=0.89\textwidth]{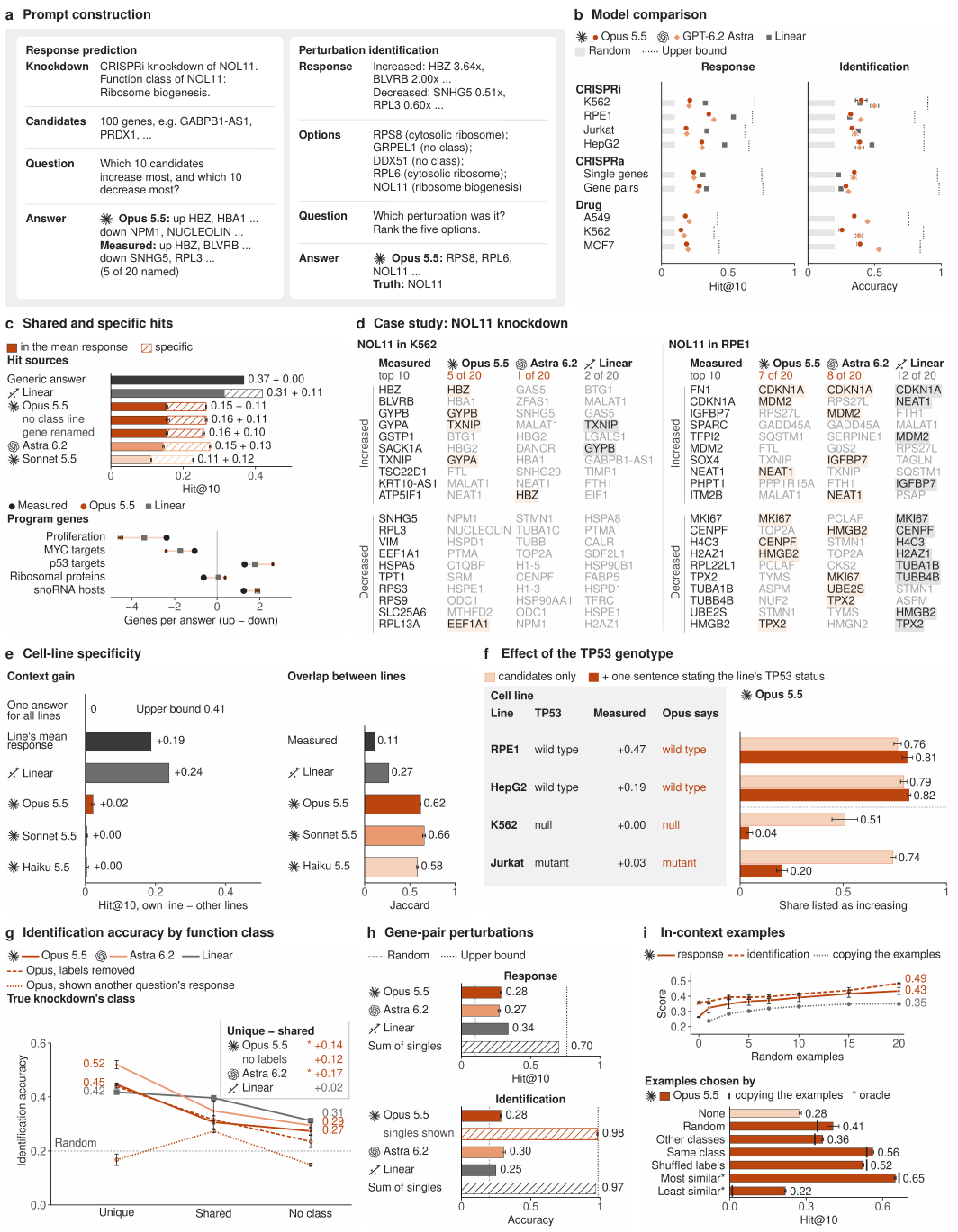}
  \caption{\textbf{Predicting responses and identifying perturbations.} \textbf{a}, Response prediction and perturbation identification prompts for one knockdown (NOL11 in K562, shortened). \textbf{b}, Response prediction hit@10 and perturbation identification accuracy in each screen. \textbf{c}, Response prediction hits on the 400 CRISPRi questions from genes of the line's mean response and from knockdown-specific genes (top), and program genes per answer (bottom). \textbf{d}, Measured top-10 genes of the NOL11 knockdown in K562 and RPE1 cells; highlighted, hits of each model; LLMs in one run. \textbf{e}, 100 CRISPRi knockdowns asked in all four lines: context gain, hit@10 against the line's own response minus against the other lines' (left), and overlap of the genes named in two lines (right). \textbf{f}, Share of core p53 targets listed as increasing, without and with the line's TP53 status in the prompt (right), beside each line's TP53 status, the measured change, and the status that Opus 5.5 names when asked, correct in all nine asks per line (left). \textbf{g}, Perturbation identification accuracy by the true knockdown's function class among the options; box, unique minus shared. \textbf{h}, CRISPRa gene pairs, including perturbation identification with the single-gene responses shown. \textbf{i}, Labeled examples in the prompt: a growing number of random examples (top) and 10 examples chosen by function class or similarity (bottom; 275 questions; $^{*}$oracle), against copying the examples. Error bars, s.d. over three runs. Stars, bootstrap over knockdown genes, Holm-corrected; * $p<0.05$, ** $p<0.01$, *** $p<0.001$.}
  \label{fig:perturbation}
\end{figure}

\subsection{Perturbation: knockdown-specific knowledge without the cell line's shared response}\label{sec:perturbation}

The two subtasks of perturbation, response prediction and perturbation identification, ask in opposite directions (\cref{fig:perturbation}a) and give different results (\cref{fig:perturbation}b). In response prediction, LLMs trail the linear model in every CRISPR screen. In perturbation identification, they are close to it, and they are ahead for gene pairs. Both subtasks stay far below the upper bound (0.67 and 0.86 for CRISPRi).

The gap in response prediction comes from the response that the knockdowns of a cell line share. One answer that lists only the shared genes already reaches a hit@10 of 0.37 (\cref{fig:perturbation}c). The linear model scores 0.31 from shared genes and 0.11 from genes that are specific to a knockdown, whereas Opus scores 0.15 and 0.11. LLMs thus match the linear model on the specific part but lose on the shared part. In its place, they give a textbook program, and they list proliferation and MYC targets as decreasing and p53 targets as increasing more strongly than measured. For the NOL11 knockdown, Opus finds in one run only 7 of the 20 true genes in RPE1 cells and 5 in K562 cells (\cref{fig:perturbation}d). The program hardly depends on the cell line. The genes that an LLM names in two lines overlap by 0.58 to 0.66, against 0.11 for the measured genes, and the answers of Opus fit their own line only 0.02 better than the other lines, against 0.24 for the linear model (\cref{fig:perturbation}e). The p53 targets show the reason. They increase in two lines with intact TP53, but not in a line without TP53 or in one with mutant TP53. Opus lists them as increasing in all four lines, and it uses its knowledge of the TP53 status only when the prompt states it (\cref{fig:perturbation}f). Perturbation identification does not need the shared part, because its five options come from one cell line. LLMs do better when only one option has the function class of the true knockdown than when a wrong option shares it (by 0.14 for Opus and 0.17 for Astra, against 0.02 for the linear model; \cref{fig:perturbation}g). The gap remains when the class labels are removed from the options (0.12 for Opus), so Opus uses its knowledge of the genes rather than the label text. 

We also test the knowledge behind these answers with a map of the similarity between the 100 CRISPRi knockdowns (\cref{fig:pertmap}a,b). We build one map from the measured responses and one from the answers of each model, after subtracting the mean answer of the model. The map of Astra agrees with the measured map as well as a map built from the answer options alone (a Spearman correlation of 0.43), and the maps of Opus and the linear model agree less (0.29 and 0.32). The measured responses of the other three cell lines agree far better (0.77; \cref{fig:pertmap}c). When we remove the information in gene annotation and in the answer options, the agreement falls to 0.25 for Astra, 0.15 for Opus, and 0.09 for the linear model (\cref{fig:pertmap}d). The agreement of the LLMs thus falls by about half, and the rest is not explained by the annotation or the answer options.

Measured data supply the missing part. When the prompt shows the measured responses of the two single genes, Opus identifies the gene pair in 0.98 of the questions, as the sum of the two responses does (0.97; \cref{fig:perturbation}h). In response prediction, on the 275 questions that have examples of the same function class, ten random examples from the same line raise its hit@10 from 0.28 to 0.41, and examples of the same function class raise it to 0.56 (\cref{fig:perturbation}i, bottom). Copying the examples scores 0.34 and 0.54, so most of the gain comes from the data. A written description of the line does not supply it. With a DepMap summary of the line's mutations and gene expression, the hit@10 of Opus changes by less than 0.01, and the summary of another line works as well on average (\cref{fig:depmap}). LLMs thus know the function of single genes, but need measured data for the response of a cell line.

\begin{figure}[!tbp]
  \centering
  \includegraphics[width=\textwidth]{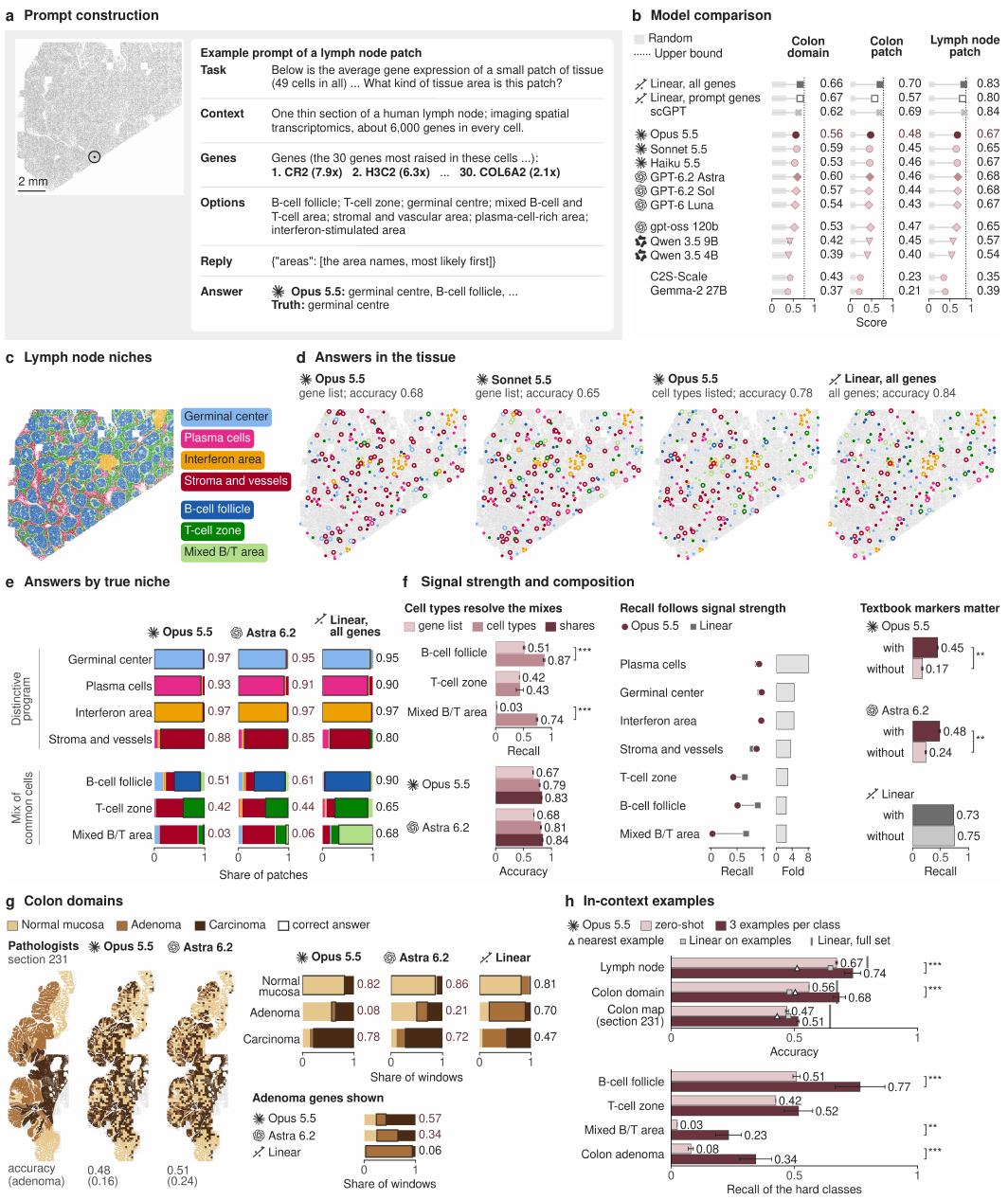}
  \caption{\textbf{Microenvironment of lymph node and colon read from local gene expression.} \textbf{a}, Prompt construction for a lymph node patch, a cell and about 40 neighbors (shortened); colon windows are built the same way. \textbf{b}, Accuracy with averaged expression in the prompt on domain recognition in the colon and patch recognition in the colon and lymph node. \textbf{c}, Niches of one lymph node section (1,554,966 typed cells). \textbf{d}, Answers at the 280 patch positions; filled, correct; ring, wrong. \textbf{e}, Answers by true niche; outlined, correct; numbers, recall. \textbf{f}, Mixed niches: recall with the gene list or the cell types, and accuracy with the gene list, the cell types or their shares (left); recall by niche against the fold of its most raised genes (middle); recall with or without the niche's textbook markers in the prompt (right). \textbf{g}, Colon: maps of section 231 by the pathologists and the models (left), answers by true domain on 300 windows (right, top), and answers in adenoma windows showing adenoma-list genes (right, bottom). \textbf{h}, Opus 5.5 with three labeled examples per class. Maps in d and g show one run; error bars, s.d. over three runs. Stars, bootstrap over patches or windows, Holm-corrected; * $p<0.05$, ** $p<0.01$, *** $p<0.001$.}
  \label{fig:microenv}
\end{figure}

\subsection{Microenvironment: distinctive niches, but not cell mixes or intermediate stages}\label{sec:microenv}

Microenvironment asks for the tissue region of a group of neighboring cells (\cref{fig:microenv}a). When the prompt averages the expression of the group, LLMs trail the linear model in all three comparisons (\cref{fig:microenv}b). Opus and Astra score 0.56 and 0.60 in domain recognition, against 0.66 for the linear model. In patch recognition, they score 0.48 and 0.46 in colon, against 0.70, and 0.67 and 0.68 in lymph node, against 0.83. The lymph node contains seven niches (\cref{fig:microenv}c), and LLMs err mostly in some of them (\cref{fig:microenv}d).

The errors concentrate in niches without a distinctive program (\cref{fig:microenv}e). LLMs recognize niches with such a program as well as the linear model, for example the germinal center (a recall of 0.97 and 0.95, against 0.95). They miss niches that differ only in the mix of common cells, such as the B-cell follicle (0.51 and 0.61, against 0.90) and the mixed B- and T-cell area (0.03 and 0.06, against 0.68). When the prompt lists the cell types instead of the genes, Opus recovers the follicle (0.87) and the mixed area (0.74), but not the T-cell zone (0.43). For two of these three niches, Opus thus knows the anatomy but does not read the mix from averaged genes (\cref{fig:microenv}f, left). Recall also follows the strength of the most raised genes of a niche (\cref{fig:microenv}f, middle). Textbook markers matter as well, because Opus recalls 0.45 of the mixed niches when a marker is shown and 0.17 when none is, whereas the linear model does not depend on them (\cref{fig:microenv}f, right). In colon, LLMs rarely recognize adenoma, the stage between normal mucosa and carcinoma (a recall of 0.08 and 0.21, against 0.70). When the prompt shows adenoma genes but no normal-mucosa genes, Opus still answers carcinoma in 0.57 of the windows (\cref{fig:microenv}g).

Labeled examples help, but they do not repair the hard cases. With three examples per class, Opus rises from 0.67 to 0.74 in patch recognition in lymph node and from 0.56 to 0.68 in domain recognition, but only from 0.03 to 0.23 in the mixed area and from 0.08 to 0.34 in adenoma (\cref{fig:microenv}h). LLMs thus recognize regions with clear marker genes, but not cell mixes or intermediate stages.

Tissue maps also let us ask whether an LLM can predict how a tissue changes after treatment. We use tissue samples taken before and after treatment, each sectioned and imaged by CODEX into a map of cells (\cref{fig:treatchange}a). Opus reads the earlier map and predicts, for each cell type, kind of neighborhood, and contact between two cell types, whether its proportion rises or falls in the later map. This analysis is not comparable with the other analyses in the paper, since its prompt shows the proportions of cell types and neighborhoods instead of gene names, and only Opus was tested on it. We therefore treat it as a case study beyond the five tasks. The tissues change with treatment. In breast tumors under immunotherapy, the proportion of tumor cells falls from 37\% to 16\%; in human melanoma after checkpoint therapy, the proportion of myeloid cells doubles; and in mouse melanoma after transfer of tumor-specific T cells, CD8 T cells peak at day 5 (\cref{fig:treatchange}b). In one breast tumor, for example, pure tumor at baseline gives way to immune and macrophage-rich neighborhoods (\cref{fig:treatchange}c). Opus predicts these changes better than random selection, but mostly from a regularity of the measured values. Across breast tumors, it answers 0.70 of the questions correctly, as does regression to the mean, a rule that predicts a fall for a value above the other patients' median and a rise below it (\cref{fig:treatchange}f, left). Its answers follow this rule in 0.85 of the questions, and where the rule fails, Opus is right in only 0.25 (\cref{fig:treatchange}f, middle). Without the tissue data, it falls to 0.61, the level of the most common direction among the other patients. The measured changes of the other patients help in part, raising Opus to 0.74 and to 0.53 where the rule fails. These results hold for composition, neighborhoods, and contacts alike (\cref{fig:treatchange}f, right).

The two melanoma datasets support this reading. In one melanoma patient, immune neighborhoods spread through the tumor after checkpoint therapy (\cref{fig:treatchange}d). Opus again follows regression to the mean, matching it in 0.85 of the questions, and scores 0.74 against 0.68 for the rule (\cref{fig:treatchange}g). The measured changes of the five other patients do not help (0.72). In mice, immune neighborhoods dominate at day 5 and give way to tumor again by day 12 (\cref{fig:treatchange}e). Regression to the mean is not defined there, and Opus answers 0.69 of the questions correctly, against 0.79 for the population prior (\cref{fig:treatchange}h). The measured changes of the other days raise it to 0.91, although all days are compared with the same untreated mice. Opus thus predicts tissue change mostly from a regularity of the measured values, and measured examples of the change help it more than its knowledge of the treatment alone.

\subsection{Lineage: fate calls follow textbook markers}\label{sec:lineage} 
 
\begin{figure}[!tbp]
  \centering
  \includegraphics[width=\textwidth]{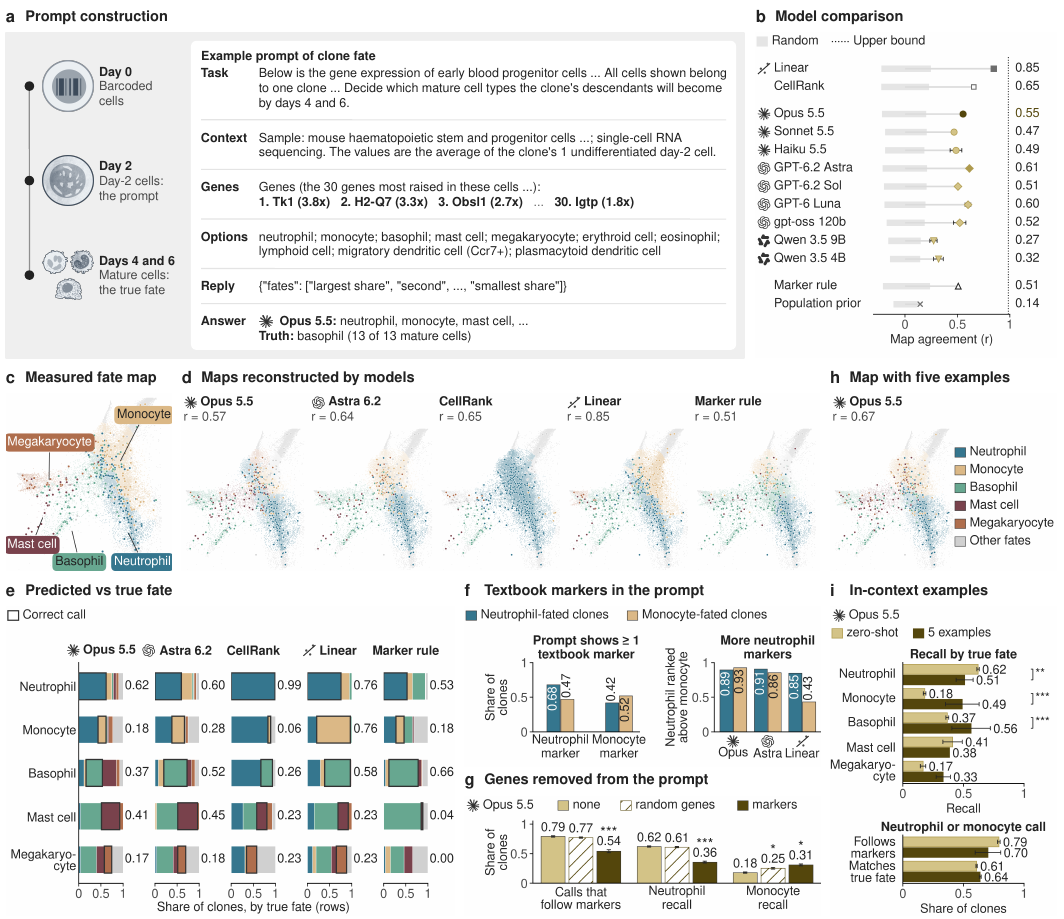}
  \caption{\textbf{Fate maps of blood progenitors reconstructed from LLM answers.} \textbf{a}, Prompt construction for LARRY lineage tracing (shortened): each of 375 barcoded clones is one prompt from its day-2 progenitors, and its mature cells at days 4 and 6 give the true fate. \textbf{b}, Agreement ($r$) of each method's fate map with the measured map. \textbf{c}, Measured fate map: clones at their day-2 position, shaded by the most common fate of the 20 nearest clones. \textbf{d}, Fate maps reconstructed from each method's first choice. \textbf{e}, Fates named for the clones of each true fate; outlined, correct. \textbf{f}, Neutrophil- and monocyte-fated clones: share whose prompt shows a textbook marker (left), and share with neutrophil ranked above monocyte when it has more neutrophil markers (right). \textbf{g}, Opus 5.5 with random genes or markers removed: calls that follow the original markers, and recall. \textbf{h}, Fate map of Opus 5.5 with five labeled examples in the prompt. \textbf{i}, Opus 5.5 without and with five examples: recall by true fate (top) and neutrophil-or-monocyte calls that follow the markers or match the true fate (bottom). Maps in d and h show one run; error bars, s.d. over three runs. Stars, paired bootstrap over clones, Holm-corrected; * $p<0.05$, ** $p<0.01$, *** $p<0.001$.}
  \label{fig:lineage}
\end{figure}

Lineage asks for the fate of a clone from its early cells (\cref{fig:lineage}a). We analyze clone fate prediction, where LLMs trail the linear model (\cref{sec:t1}). We place each of the 375 clones at the position of its day-2 cells and color it by the predicted fate. This gives one fate map for each model, and we compare it with the measured map. The maps of Opus and Astra agree with the measured map at a correlation of 0.55 and 0.61 (\cref{fig:lineage}b). These values lie between CellRank (0.65; \citealp{lange2022,weiler2024}), which infers fates from the similarity between cells, and a rule that scores each fate by its marker genes (0.51). They are far below the linear model (0.85). The LLM maps show the neutrophil and basophil regions, but not the megakaryocyte region (\cref{fig:lineage}c,d).

The errors concentrate in a few fates (\cref{fig:lineage}e). Opus and Astra miss most monocyte clones (a recall of 0.18 and 0.28, against 0.76 for the linear model), and they most often call these clones neutrophils (0.44 and 0.38). They recognize neutrophil clones better (0.62 and 0.60, against 0.76). Megakaryocyte clones are hard for every model (0.17 and 0.18, against 0.23). Textbook markers help to explain the confusion of monocytes with neutrophils (\cref{fig:lineage}f). At least one neutrophil marker, such as \emph{Mpo} or \emph{Elane}, appears in 0.68 of the prompts of neutrophil clones, but also in 0.47 of those of monocyte clones. When a prompt has more neutrophil than monocyte markers, Opus ranks neutrophil above monocyte for 0.89 of the neutrophil clones and for 0.93 of the monocyte clones. The linear model still separates the two (0.85 and 0.43). We then remove the markers from the prompt (\cref{fig:lineage}g). The calls of Opus agree with the original markers in 0.79 of the neutrophil and monocyte clones before the removal, but only in 0.54 after it. They change little when random genes are removed (0.77). The recall falls from 0.62 to 0.36 in neutrophil clones and rises from 0.18 to 0.31 in monocyte clones, whereas the map agreement rises from 0.55 to 0.62. Textbook markers thus steer the calls of Opus, even to a wrong fate.

A ranked answer gives the order of the fates but not their proportions, although one progenitor can give rise to several fates. Most clones, however, give one main fate. In 0.73 of them, one fate makes up at least 90\% of the mature cells (\cref{fig:fateshares}a). We also ask Opus for the proportion of each fate. Its proportions differ between clones, but they follow the measured proportions less closely than those of the linear model (\cref{fig:fateshares}b). For the split between neutrophils and monocytes, the correlation with the measured split rises only from 0.27 with a ranking to 0.34 with proportions, against 0.60 for the linear model. On average, Opus gives monocytes and basophils too low a proportion and puts about a fifth of each clone on fates that rarely appear (\cref{fig:fateshares}c). The gap to the linear model thus does not come from the ranked answer.

Labeled examples help. With five labeled clones in the prompt, the map agreement of Opus rises from 0.55 to 0.78, and its accuracy rises from 0.36 to 0.48 (\cref{fig:lineage}h shows one run). Its recall rises from 0.18 to 0.49 in monocyte clones and from 0.17 to 0.33 in megakaryocyte clones, but falls from 0.62 to 0.51 in neutrophil clones. The calls also follow the markers less often (from 0.79 to 0.70; \cref{fig:lineage}i), although the runs with examples vary more than those without. LLMs thus rely on textbook markers, and a few examples reduce this reliance.
\section{Related Work}\label{sec:related}

\paragraph{LLMs for single-cell analysis.}
The uses of LLMs in single-cell analysis range from one question to a whole analysis. The simplest use is cell annotation, in which an LLM reads marker genes and names the cell type. GPT-4 does so in close agreement with experts~\citep{hou2024}, and recent LLMs are more accurate than traditional annotation tools~\citep{xiao2025celltyping}. LLMs can also name the tissue niche of neighboring cells from their genes~\citep{wei2025niches}. Other models read the expression profile of a cell as a ranked list of genes~\citep{levine2024,rizvi2025} or as an embedding linked to text~\citep{chen2025genept,schaefer2026}. Agents go furthest and run whole analyses~\citep{xiao2026cellagent,alber2026}. However, each study uses its own task, data, and metric. An LLM that annotates cells well may still fail to predict the effect of a perturbation or the fate of a cell. The performance of LLMs across single-cell tasks therefore remains unclear. CellExam poses all five tasks in one format, so that their scores can be compared.

\paragraph{Benchmarks of LLMs on cellular data.}
Some benchmarks test the workflow of an agent~\citep{workman2026scbench,diks2026scbenchlong}, and others test the answers of the LLM itself. Two of the latter cover more than one single-cell task~\citep{zhang2025cellverse,zhao2026scarena}, and both report clear limits. In CellVerse, no LLM predicts drug responses significantly better than random guessing~\citep{zhang2025cellverse}. In SC-Arena, LLMs perform unevenly, particularly on tasks that need mechanistic or causal understanding~\citep{zhao2026scarena}. However, neither of these two includes a simple trained model or an upper bound, so their scores are hard to judge. Simple models are a useful reference, because even single-cell foundation models often do not exceed them~\citep{kedzierska2025,ahlmanneltze2025,csendes2025,wenteler2025}. Benchmarks of perturbations do include references. PerturbQA compares LLMs with trained models~\citep{wu2025perturbqa}. AssayBench also includes a performance ceiling, and its zero-shot LLMs outperform trained baselines but stay far below the ceiling~\citep{debrouwer2026assaybench}. A score, however, does not explain an answer. In cell annotation, the order of the marker genes hardly changes the answers~\citep{crowley2025}. In perturbation, the predictions follow the general tendency of a gene to respond rather than the effect of the perturbation~\citep{yuan2026plausibility}. Each of these studies covers one task, so the contribution of LLM knowledge and the basis of LLM answers remain unclear in other tasks. CellExam measures this knowledge in labeled examples and finds this basis by changing the prompt in all five tasks.

\section{Discussion}\label{sec:discussion}

We asked whether LLMs can carry out the five analyses common in single-cell studies, and how well they perform each of them. CellExam gives a clear answer. The best LLMs exceed random selection in every task, but a linear model trained on other data from the same experiment scores higher in most subtasks. The errors of the LLMs follow one pattern. LLMs answer well when the literature already describes the genes in the prompt, and they fail when the answer depends on the state of the cells at hand. LLMs thus carry the textbook knowledge of genes, but they make little use of the measured state of the cells. LLMs are therefore useful when their knowledge covers the question, and the next step is to combine this knowledge with the measured data of the cells.

This pattern reflects how LLMs read a prompt. The gene names carry most of the signal, and the expression values add little. A name is enough when a gene means much the same in many cells, as for coarse cell types, direct receivers of a signal, and distinctive niches. It is not enough when the answer depends on the context, such as the cell line of a knockdown, the cells that relay a signal, the mix of cell types in a niche, or the fate of one progenitor. LLMs often have the needed knowledge but do not use it. Opus knows the TP53 status of a cell line, but it uses this knowledge only when the prompt states it. It also recognizes a lymph node follicle far more often when the prompt lists the cell types instead of the genes. One possible explanation is that text describes the typical role of a gene, whereas a profile describes one state. LLMs thus know much biology but cannot always link it to the cells.

LLMs are most useful when labels are scarce. Without any labels, the knowledge of Opus is worth hundreds of labeled examples in cell annotation, cell--cell interaction, and perturbation identification. A linear model does not exceed Opus in signal prediction, perturbation identification for gene pairs, or reprogramming prediction, even with its full training set. With a few labels, Opus with examples in its prompt scores higher on average than simple methods that see only these examples. With many labels, the linear model has the higher average score in four of the five tasks. The number of labels therefore guides the choice of a model. For a new tissue or a new perturbation, a researcher may start with an LLM, add a few measured examples to its prompt, and train a model once more labels are available. The response to a perturbation is the exception. There, the knowledge of Opus is worth only about two labeled perturbations, so the examples must come from the experiment itself.

These results suggest two directions for future work. The first concerns evaluation. The score of an LLM is hard to judge without a random answer, a trained linear model, and an upper bound, and a test with replaced gene names shows whether a model reads the cells or only the names. The second concerns models. An LLM needs measured data next to its knowledge. When the prompt shows how the answer options respond to other cytokines, the accuracy of Opus in receiver prediction rises from 0.55 to 0.76. In cell annotation and perturbation, simple methods that see only the examples recover much of the gain of Opus, so the data matter as much as the model. Training an LLM on cells written as text may not be enough. In our tasks, C2S-Scale, which was trained on such data, does not score higher than Gemma-2, its base model. Future cell models may therefore need to combine textbook knowledge with measurements of the cells at hand.

Our study has three main limitations. First, an LLM may have memorized the public datasets of CellExam, and memorized results would raise its scores without any reading of the cells. In a test, we named the source study in the prompt, and the scores hardly changed (\cref{sec:t1}). This test, however, cannot rule out that an LLM recognizes a dataset from its genes alone. Second, a prompt loses information, because it shows only the top 20 to 30 genes of a profile. A part of the lost information may be noise, since single-cell measurements miss many expressed genes. Our results agree with this view. Opus gains little from more genes in most subtasks, and the linear model loses only 0.04 on average when it sees only the genes in the prompt. Third, our data are limited at three levels. The tasks rest on only 18 datasets. Some datasets hold few samples, such as one lymph node section and colon sections from six donors. Some subtasks also have few questions, such as the 83 questions of receiver prediction. Larger and more diverse data will make the results more certain, and the released pipeline allows CellExam to grow with new datasets. CellExam can then serve as a common yardstick for models that combine textbook knowledge with measured cells.

\bibliographystyle{plainnat}
\bibliography{references}

\clearpage
\appendix
\crefalias{section}{appendix}\crefalias{subsection}{subappendix}
\setcounter{figure}{0}\renewcommand{\thefigure}{A\arabic{figure}}
\setcounter{table}{0}\renewcommand{\thetable}{A\arabic{table}}
\setcounter{equation}{0}\renewcommand{\theequation}{A\arabic{equation}}

\section{Datasets}\label{sec:datasets}

\begin{table}[!htbp]
\caption{\textbf{Datasets used in the benchmark.} Cells, genes and samples are counted in the files as read, before the benchmark's filters (for sci-Plex~3, the cells of one line; for the Immune Dictionary, the cells of the authors' 14 annotated cell types). Samples are each dataset's units. PFC, prefrontal cortex.}
\label{tab:datasets}
\centering\footnotesize\setlength{\tabcolsep}{2.2pt}
\begin{tabular*}{\textwidth}{@{\extracolsep{\fill}}llrrll@{}}
\toprule
Dataset & Assay & Cells & Genes & Samples & Reference \\
\midrule
\multicolumn{6}{@{}l}{\textbf{Cell annotation: cell atlases, human}} \\
\quad Lung & scRNA-seq & 584,944 & 27,402 & 107 donors & \citet{sikkema2023} \\
\quad Kidney & sn- and scRNA-seq & 304,652 & 33,140 & 67 donors & \citet{lake2023} \\
\quad Blood & scRNA-seq & 1,821,725 & 32,357 & 108 donors & \citet{gong2025} \\
\quad Gut & scRNA-seq & 1,358,573 & 35,461 & 233 donors & \citet{oliver2024} \\
\quad Brain, PFC & snRNA-seq & 4,140,453 & 34,176 & 1,042 donors & \citet{lee2026} \\
\addlinespace
\multicolumn{6}{@{}l}{\textbf{Cell--cell interaction: cytokine injections, mouse lymph node}} \\
\quad Immune Dictionary & scRNA-seq & 117,282 & 31,053 & 272 mice & \citet{cui2024} \\
\addlinespace
\multicolumn{6}{@{}l}{\textbf{Perturbation: perturbation screens, human}} \\
\quad\emph{CRISPR interference} \\
\qquad K562 & Perturb-seq & 310,385 & 8,563 & 48 batches & \citet{replogle2022} \\
\qquad RPE1 & Perturb-seq & 247,914 & 8,749 & 56 batches & \citet{replogle2022} \\
\qquad Jurkat & Perturb-seq & 262,956 & 8,882 & 55 batches & \citet{nadig2025} \\
\qquad HepG2 & Perturb-seq & 145,473 & 9,624 & 56 batches & \citet{nadig2025} \\
\quad\emph{Drugs} \\
\qquad A549 & sci-Plex 3 & 244,281 & 110,983 & 20 batches & \citet{srivatsan2020} \\
\qquad K562 & sci-Plex 3 & 173,652 & 110,983 & 16 batches & \citet{srivatsan2020} \\
\qquad MCF7 & sci-Plex 3 & 344,862 & 110,983 & 16 batches & \citet{srivatsan2020} \\
\quad\emph{CRISPR activation} \\
\qquad K562, gene pairs & Perturb-seq & 111,445 & 33,694 & 8 batches & \citet{norman2019} \\
\addlinespace
\multicolumn{6}{@{}l}{\textbf{Microenvironment: spatial transcriptomics, human}} \\
\quad Colon & CosMx WTx & 3,467,258 & 18,878 & 6 donors, 8 sections & \citet{crowell2025} \\
\quad Lymph node & CosMx 6K & 1,852,946 & 6,175 & 1 section & \citet{bruker2024} \\
\addlinespace
\multicolumn{6}{@{}l}{\textbf{Lineage: lineage tracing, mouse}} \\
\quad Hematopoiesis & LARRY barcoding & 130,887 & 25,289 & 35 libraries & \citet{weinreb2020} \\
\quad Reprogramming & CellTag barcoding & 104,679 & 22,630 & 2 time courses & \citet{biddy2018} \\
\bottomrule
\end{tabular*}
\end{table}

CellExam is built from 18 public datasets (\cref{tab:datasets}). The table counts the cells, genes, and samples of each file as read, before our preprocessing.

\subsection{Cell annotation}
Cell annotation needs cells whose types experts have already labeled, at several levels from coarse classes to fine subtypes. Large cell atlases provide such labels, and we use five human atlases of different tissues. The lung atlas is the core Human Lung Cell Atlas~\citep{sikkema2023}, and the kidney atlas~\citep{lake2023} consists mostly of single-nucleus data. The blood atlas is the Human Immune Health Atlas~\citep{gong2025}, the gut atlas is the Pan-GI Cell Atlas~\citep{oliver2024}, and the brain atlas covers the prefrontal cortex~\citep{lee2026}. The questions ask about healthy tissue, so we keep only healthy cells and remove prenatal samples. This leaves 584,944 cells from 107 donors in the lung, 107,701 cells from 31 donors in the kidney, 1,053,414 from 63 in the blood, 743,614 from 157 in the gut, and 1,254,311 from 307 in the brain.

\subsection{Cell--cell interaction}
Most methods for cell--cell interaction infer it from the expression of ligands and receptors, so they do not show which cells actually respond to a signal. The Immune Dictionary~\citep{cui2024} measures these responses directly. In this experiment, each of 86 cytokines was injected into three mice, and PBS was injected into 14 mice as a control. Four hours later, the cells of the draining lymph nodes were profiled by single-cell RNA sequencing. Each cytokine was given alone, so the cells that change after its injection are the cells that respond to it, either directly or through other cells. We use the authors' annotation of 14 immune cell types, which covers 117,282 cells from 272 mice. We also use their test of differential expression between each cytokine and PBS in every cell type, which calls a gene changed at a false discovery rate of at most 0.05 and an absolute log$_2$ fold change of at least 0.25.

\subsection{Perturbation}
Perturbation screens switch genes off or on, or add drugs, and measure how every cell responds. We use eight screens of human cell lines, which cover three kinds of perturbation. Four are CRISPR interference (CRISPRi) Perturb-seq screens of essential genes, in K562 and RPE1 cells~\citep{replogle2022} and in Jurkat and HepG2 cells~\citep{nadig2025}. Because they knock down the same genes in four cell lines, they show how the response to one knockdown differs between lines. Three are sci-Plex~3 drug screens in A549, K562, and MCF7 cells~\citep{srivatsan2020}, in which each drug acts at 10\,\textmu M for 24\,h. The last is a CRISPR activation (CRISPRa) Perturb-seq screen in K562 cells~\citep{norman2019}. It activates single genes and pairs of genes, so the response to a pair can be compared with the responses to its two genes.

Many perturbations barely change the cells, and a question about them would have no clear answer. We therefore keep a perturbation only if its effect is larger than the noise among control cells. To measure the effect, we count the genes that a perturbation changes in one half of its cells ($|z| > 3$, without the target and the genes within 100\,kb of it). The perturbation passes if this count exceeds the 95\% bound of the same count among equally many control cells. In CRISPRi, 251 genes pass strongly in all four lines. We ask about 100 of them in every line, and 30 others form a reference pool. In sci-Plex~3, 30 passing drugs per line form the pool, and we ask about 208 drugs. In CRISPRa, we ask about the 129 pairs for which the pair and both single genes pass, and about the 72 single genes of these pairs. 

\subsection{Microenvironment}
Spatial transcriptomics measures the expression of each cell together with its position, so a group of neighboring cells can be placed in its tissue region. We use two such datasets, one of colon and one of lymph node. The colon data~\citep{crowell2025} were measured by CosMx whole-transcriptome imaging, and they contain 8 sections from 6 donors, with 3.2 million cells of 43 cell types after quality control. Two pathologists drew the tissue domains on these sections and labeled them as normal mucosa, adenoma, or carcinoma, which mark the path from healthy tissue to colon cancer. The authors also defined niches by the mix of cell types around each cell. The lymph node data~\citep{bruker2024} come from one human section with 1.85 million cells, measured with the CosMx 6K panel. We define its niches with the same rule as in colon.

\subsection{Lineage}
A snapshot of gene expression cannot show what an early cell will become. Lineage tracing solves this problem by marking early cells with heritable barcodes, so that their descendants can be found later and linked to them. We use two such datasets from mouse. LARRY~\citep{weinreb2020} follows blood progenitors as they mature in culture, and it records 5,864 barcoded clones. CellTag~\citep{biddy2018} follows the reprogramming of embryonic fibroblasts into induced endoderm progenitors (iEPs), in which some lineages become iEPs and others do not.

\section{Task details}\label{sec:tasks-metrics}

This appendix describes how we build the questions of each task. 
\subsection{Cell annotation}
Cell annotation asks for the type of a cluster of cells at three levels. To keep the questions apart from the training data, we split the donors of each atlas at random into two halves. Half~A gives the questions, and half~B gives the training cells of the baselines and the in-context examples. The halves hold 54 and 53 donors in the lung, 16 and 15 in the kidney, 32 and 31 in the blood, 79 and 78 in the gut, and 154 and 153 in the brain.

The atlases label single cells, but our questions show clusters, so we first cluster the half-A cells without their labels. We cluster three times in a row. Level~1 clusters all cells, Level~2 clusters each Level-1 cluster again, and Level~3 clusters each Level-2 cluster again (Leiden, resolution 0.2 at Level~1 and 0.5 below). Each clustering uses log1p CP10k, the 2,000 most variable genes, 50 principal components, and 15 neighbors. It also corrects for the donor with Harmony, because without this correction 31\% of the Level-3 clusters of the blood atlas came from a single donor. A cluster with fewer than 100 cells is not split again. A cluster becomes a question if at least 50 of its cells have a resolved label at its level, its parent cluster is also a question, and the upper bound is above 0. This gives 85, 610, and 1,943 questions at Levels 1--3.

The options follow the label tree of the atlas. At Level~1, the options are all Level-1 labels of the atlas (4 to 9). At Levels 2 and 3, they are the subtypes of the label that the model chose one level up (up to 13), so each model follows its own chain of answers. If the chosen label has only one subtype, that subtype is taken without asking. If it has none, the chain ends, and the questions below it score 0.

\subsection{Cell--cell interaction}
Cell--cell interaction asks which cell type responds to a cytokine, or which cytokine a cell type responds to. We measure the response of a cell type to a cytokine as the number of genes that the authors found changed against PBS. Each question has five options and one answer. The answer must change at least 50 genes, and at least three times as many as any other option, so that it is clearly the right one. Receiver prediction (83 questions) names the injected cytokine and shows five cell types at rest, labeled A to E. Signal prediction (139 questions) shows one cell type at rest and lists five cytokines.

The wrong options need care. Some cell types respond to many cytokines, and a rule that simply picks such a cell type scored 0.60 and 0.67 in the two subtasks when we chose the wrong options at random. We therefore choose wrong options that respond as broadly as the answer. In receiver prediction, the wrong options are cell types that change by at most a third as many genes as the answer, and we keep the four whose number of responses to other cytokines is closest to that of the answer. In signal prediction, the wrong options are cytokines that change some cell type by at least 50 genes but this cell type by at most a third as many genes as the answer. We keep the four whose number of responding cell types is closest to that of the answer.

We also keep a few answers from dominating. Without a limit, cDC1 or cDC2 cells were the answer to 48 of 125 receiver prediction questions. We therefore keep at most eight questions per answer cell type and six per answer cytokine, and we prefer the questions whose strongest wrong option responds least compared with the answer. The final questions cover 28 cytokines and 13 answer cell types in receiver prediction, and all 14 cell types and 35 answer cytokines in signal prediction. The answer changes a median of 170 genes, and the strongest wrong option a median of 0.18 times as many.

\subsection{Perturbation}
Perturbation asks in two directions. Response prediction names a perturbation and asks which genes change, and perturbation identification shows the changed genes and asks which perturbation caused them. We measure a response as the log$_2$ fold change of pseudobulk CP10k against control cells. To keep the prompt and the truth apart, we split the cells of each perturbation into two halves. The prompts of perturbation identification show half~A, and the truth of response prediction comes from the cells of half~B.

Response prediction lists 100 candidate genes, and the model names 10 that increase and 10 that decrease. Twenty candidates are the true genes, the 10 largest increases and decreases in half~B (for CRISPRi, without the target and the genes within 100\,kb of it). The other 80 are wrong genes that look like true ones. For each true gene, we take the four genes closest to it in control expression and in general responsiveness to perturbations.

Perturbation identification shows the 10 largest increases and decreases of half~A and lists five options. The options are the true perturbation and four other perturbations asked in the same cell line. Each option shows its function class, which is a Complex Portal complex or a Reactome pathway for a gene~\citep{meldal2022,milacic2024} and the class and target for a drug. The shown genes leave out the targets of all options and their neighbors, so the answer cannot be read from its own target. CRISPRa questions use the same formats without the class. In all, perturbation has 1,618 questions. The perturbations that pass our filter but are not asked train the linear baselines and provide the in-context examples.

\subsection{Microenvironment}
Microenvironment asks for the tissue region of a group of neighboring cells. Each group is shown in two forms, as a list of cells and as their averaged expression, so 900 groups give 1,800 questions.

Patch recognition shows a target cell with every cell within three contact steps, about 40 cells, and asks for its area. In colon, the areas are the authors' niches, which group cells by the mix of cell types within 50\,\textmu m (k-means, ten niches). Three of these niches lie along one gradient of epithelial density, so we merge them into one and keep eight areas. We take 40 patches per area (320 questions). In lymph node, we define niches by the same rule and merge niches whose average mixes correlate at 0.9 or more. This gives seven areas with 40 patches each (280 questions).

Domain recognition shows the 80 cells nearest to a center in colon and asks for the domain that the pathologists drew. Each window lies at least 90\% in one domain, so that its answer is clear. We take 100 windows per domain (300 questions).

\subsection{Lineage}
Lineage asks what early cells will become. Clone fate prediction shows the early cells of a LARRY clone and asks for the mature cell types of the clone. We use clones with at least one undifferentiated cell on day~2, at least three mature cells on days 4 and 6, and a single most common fate. We keep at most 100 clones per fate, which gives 375 questions (100 neutrophil, 100 monocyte, 100 basophil, 26 mast-cell, 26 megakaryocyte, and 23 other clones). The model ranks ten mature cell types, and the truth is the most common fate of the clone.

Reprogramming prediction shows the early cells of a CellTag lineage and asks whether the lineage will become iEPs. Each independent lineage is one question, and its prompt shows the cells of days 0--9 that are not yet typed as iEPs. The truth is the outcome of most of the lineage's typed cells on days 15--28, either reprogrammed (iEP) or not (fibroblast-like or intermediate). We remove lineages with tied outcomes, which leaves 150 questions.
\section{Models}\label{sec:models}

\subsection{Reference models}\label{sec:linear}

\paragraph{Random.} The random baseline is the average score of an answer drawn with equal chances. It is $1/k$ for $k$ options and 0.10 for hit@10. In cell annotation, the random answerer picks an option at each level and follows its own chain.

\paragraph{Linear model, all genes.} Each task has a linear model that is trained on other data from the same experiment and never on the question itself. The training data are other donors in cell annotation, other cytokines or cell types in cell--cell interaction, and other perturbations of the same cell line in perturbation. In microenvironment, they are other sections or the other half of the slide, and in lineage, other clones or lineage families. The model uses all measured genes, usually as 50 principal components of the 2,000 most variable genes. In cell annotation, microenvironment, and lineage, it is a logistic regression. In cell--cell interaction, it is a logistic regression on four features of a cell type and a cytokine. These are the receptor level of the cell type at rest (the level of the least expressed receptor subunit), its response to other cytokines that share a receptor subunit, its general responsiveness, and the reach of the cytokine. In perturbation, it is the linear model of \citet{ahlmanneltze2025}, which predicts a response from the embedding of the perturbed gene. 

\paragraph{Linear model, prompt genes.} This model sees only the genes that the prompt shows, so it tells how much information the prompt keeps. It is the same model as the one above, trained on the shown genes only. In cell--cell interaction, it reads the receptor level from the shown genes. In response prediction, the prompt shows no profile, so this model equals the one above.

\paragraph{Upper bound.} The upper bound is the highest score among the references, including a reference that reads the measured data of the question itself. In cell annotation, an oracle picks the option that holds most of the cluster's cells at every level. In cell--cell interaction, the reference picks the option whose response in one mouse agrees best with the other two mice. It exists only for the questions with at least 5 cells of every option in each mouse (34 of 83 and 80 of 139), but it still sets the upper bound. In perturbation and lineage, one half of the cells answers for the other half. In microenvironment, a logistic regression reads the true cell-type mix of the shown cells.

\paragraph{Voting.} Voting uses only the labeled examples that an LLM sees in its prompt. It answers with the label of the most similar example. In cell--cell interaction, it answers with the most common answer among the examples, and in response prediction, with the genes that the examples list most often.

\paragraph{Linear model, same examples.} This control also uses only the examples in the prompt. It trains the prompt-gene linear model on these examples alone.

\paragraph{Copying the examples.} In response prediction, this rule copies the measured responses of the examples. It names the candidates that change most on average among them.

\subsection{LLMs}\label{sec:llms}

Each LLM answers each question in an independent request with the same system prompt and instruction text (\cref{sec:prompts}). We read the last JSON object of a reply and match it to the options. An unanswered or unreadable reply scores 0, and at least 99.1\% of the replies of each LLM are readable.

\paragraph{Claude.} We evaluate Claude Opus 5.5, Sonnet 5.5, and Haiku 5.5~\citep{anthropic2026haiku55,anthropic2026opus55,anthropic2026sonnet55} with reasoning effort ``medium'' and without tools.

\paragraph{GPT.} We evaluate GPT-6.2 Astra, GPT-6.2 Sol, and GPT-6 Luna~\citep{openai2026gpt6,openai2026gpt62} with reasoning effort ``medium'' and without tools. We run the open-weight gpt-oss-120b~\citep{openai2025gptoss} on our own GPUs with vLLM and its recommended settings.

\paragraph{Qwen.} We run Qwen3.5-9B and Qwen3.5-4B~\citep{qwen2026qwen35} on our own GPUs with vLLM, with their recommended settings and thinking on.

\paragraph{Gemma.} Gemma-2 27B~\citep{gemma2024} is a base model without instruction tuning. It continues the prompt after an answer header, with greedy decoding. It rarely writes valid JSON, so we also accept the first option that its reply names.

\subsection{Single-cell foundation models}

\paragraph{scGPT.} We use the whole-human scGPT checkpoint~\citep{cui2024scgpt} without fine-tuning. Its embeddings replace the gene data in the input of the linear model of each task. We report scGPT as a reference and do not rank it.

\paragraph{C2S-Scale.} C2S-Scale-Gemma-2-27B~\citep{rizvi2025} is an LLM trained on cells written as ranked gene lists. We query it and read its replies in the same way as Gemma-2 27B. It often writes a list of genes instead of an option. An option can be read from 87\% of its replies, and an unreadable reply scores 0.

\subsection{Statistical methods}

\paragraph{CellTypist.} In cell annotation, we train CellTypist 1.7.1~\citep{dominguezconde2022} on the same cells as the linear model.

\paragraph{Receptor rules.} In cell--cell interaction, three rules use one fact each, without any training (\cref{fig:cci}b). The receptor rule picks the option with the highest receptor level, using the receptors of each cytokine in CellChatDB~\citep{jin2025}. The receptor-partner rule picks the option that responds most to cytokines that share a receptor subunit. The responder prior picks the cell type that responds to the most other cytokines, or the cytokine that changes the most other cell types.

\paragraph{CellRank.} In clone fate prediction, CellRank~\citep{lange2022,weiler2024} infers fates from the similarity between cells and does not use the barcodes. The fate probabilities of a clone are the average over its day-2 cells.

\paragraph{Marker rule.} In clone fate prediction, the marker rule tests how far textbook markers alone go. It picks the fate whose markers in PanglaoDB~\citep{franzen2019} have the largest summed log$_2$ fold in the prompt. We fixed this rule before any result.

\paragraph{Population prior.} In clone fate prediction, this rule ranks the fates by their frequency among training clones from the same sorted progenitor population.
\section{Metrics}\label{sec:metrics}

Each question gets a score $s_q$, and the score $S$ of a subtask is the mean over its questions.

\paragraph{Accuracy over cells.} A cluster in cell annotation usually holds cells with several labels, so an answer can be partly right. We therefore score the share of the cluster's labeled cells that carry the answered label,
\begin{equation}\label{eq:cell-accuracy}
  s_q = N_q(\hat a_q) / N_q .
\end{equation}
Here $\hat a_q$ is the answered label, $N_q$ counts the cells of the cluster with a label at the level of the question, and $N_q(a)$ counts those with label $a$. We average these scores within each atlas first, and then over the five atlases with equal weight.

\paragraph{Accuracy.} The other choice questions have one correct option, so they score 1 for the correct answer and 0 otherwise. This holds for cell--cell interaction, perturbation identification, microenvironment, and lineage. A model that ranks the options answers with its first option. A baseline that ties the correct option with others scores one over the number of tied options.

\paragraph{Hit@10.} Response prediction lists 100 candidate genes, of which 10 increase and 10 decrease most in the measured data. The score is the share of these 20 true genes that the model names in the right direction,
\begin{equation}\label{eq:hit}
  s_q = \tfrac{1}{20} \left( |\hat I_q \cap I_q| + |\hat D_q \cap D_q| \right) .
\end{equation}
Here $I_q$ and $D_q$ hold the true increased and decreased genes, and $\hat I_q$ and $\hat D_q$ hold the genes that the model names in each direction, at most 10 each.

\paragraph{Scaled score.} The subtasks differ in how well a random guess scores and in how high a score is possible. To compare them, we rescale each score $S$ so that the random baseline $R$ becomes 0 and the upper bound $U$ becomes 1 (\cref{sec:linear}),
\begin{equation}\label{eq:scaled}
  S' = (S - R) / (U - R) .
\end{equation}
To average over the five tasks, we first average the subtasks of each task and then the tasks, so that every task counts equally. \Cref{tab:results} and \cref{fig:overview}g use raw scores, and the top row of \cref{fig:overview}f uses scaled scores.

\section{Experimental details}\label{sec:methods}

\subsection{Equivalent training examples}\label{sec:equivalent}

To express LLM knowledge in labeled examples, we retrain the default linear model of each subtask on fewer training examples. We use about eight training sizes on a roughly geometric grid, from the smallest size that can be fitted to the full training set. A training example is a labeled cell, a cell type--cytokine pair, a perturbation, a patch or window, or a clone or lineage, depending on the task. Each size below the full set is drawn five times and keeps every class where possible. The equivalent number of training examples $e^*$ is the size at which the linear model reaches the scaled score $S'$ of an LLM (\cref{fig:learning}b). Let $e_i$ be the training sizes and $m_i$ the mean scaled score of the linear model at size $e_i$. At the first two neighboring sizes with $m_i < S' \le m_{i+1}$, we interpolate linearly in the logarithm of size,
\begin{equation}\label{eq:equivalent}
  \ln e^* = \ln e_i + (S' - m_i) / (m_{i+1} - m_i) \cdot ( \ln e_{i+1} - \ln e_i ) .
\end{equation}

\subsection{In-context examples}\label{sec:incontext}

The labeled examples come from the training data of the linear models, so they never share cells, perturbations, or units with the question. Each example shows a profile in the format of the question, followed by its label, and the examples come before the unchanged question. In cell annotation, each option gets three examples, each the mean profile of a third of its half-B cells. In cell--cell interaction, the examples are five solved questions of the same subtask. In response prediction, they are 20 held-out perturbations of the same cell line, each with its 10 largest increases and decreases, and we also ask with the first 1 to 19 of them. In microenvironment, each area or domain gets three training examples in the averaged form. In lineage, clone fate prediction shows one clone per common fate, and reprogramming prediction shows five lineages from other families. Opus~5.5 answers every set.

\subsection{Prompt variants}\label{sec:variants}

Each variant changes only the profile in the prompt, and Opus~5.5 answers it. Without numbers, the prompt keeps the gene names and drops their folds. With a shuffled order, it lists the same genes in random order. With random identifiers, every gene symbol in the question, including those in the options, becomes a random code, and the answers are mapped back before scoring. Without a profile, the prompt keeps only its text and options. The variants cover every subtask except response prediction, whose prompt shows no profile. In cell annotation, they start from the prompt without gene descriptions, and the full prompt keeps them. To vary the number of genes, we show 10 to 50 genes in cell annotation, 10 or 100 genes per cell type in cell--cell interaction, and 3 to 20 genes per direction in perturbation identification.

\subsection{Analyses by task}\label{sec:analyses}

\paragraph{Cell annotation.} For the gene names in the options (\cref{fig:annotation}g), we group each Level-2 or Level-3 question on the oracle's chain by whether a gene named in the correct label, only in another option, or in no option is among the 30 genes of the prompt. In the masked prompts, every gene symbol in an option label becomes a neutral code (type-A, type-B, and so on), and the answers are mapped back to the labels.

\paragraph{Perturbation.} The programs of \cref{fig:perturbation}c are MSigDB hallmark sets~\citep{liberzon2015} for proliferation, MYC targets, mTORC1 signaling, TNF-$\alpha$ signaling, the unfolded protein response, and heme metabolism, together with curated sets of p53 targets, ribosomal-protein genes, histone genes, and snoRNA-host and nuclear lncRNA genes. To compare cell lines (\cref{fig:perturbation}e), we ask the 400 CRISPRi response prediction questions again with one candidate list per knockdown, the same in all four lines. In the p53 test (\cref{fig:perturbation}f), we add six core p53 targets to the candidates and ask once without and once with a line that states the TP53 status of the cell line~\citep{bairoch2018}. For the choice of examples (\cref{fig:perturbation}i), Opus~5.5 sees ten examples chosen at random, from the same function class, from other classes only, or by the most or least similar measured responses, and the same-class examples once more under the names and classes of unrelated perturbations. In the similarity maps (\cref{fig:pertmap}), gene annotation comprises a shared CORUM complex, the STRING score, the Gene Ontology similarity, and a shared function class~\citep{tsitsiridis2023,szklarczyk2023,ashburner2000,go2023}.

\paragraph{Microenvironment.} The composition test (\cref{fig:microenv}f) lists every cell of a patch by its annotated cell type, or gives the shares of the cell types, instead of the genes. The colon map (\cref{fig:microenv}g) asks about the window of the 80 cells nearest to each point of a 140\,\textmu m grid on one section. We fixed the gene lists of adenoma and normal mucosa from the literature before any result.

\paragraph{Lineage.} Each clone sits at the mean position of its day-2 cells on the authors' layout~\citep{weinreb2020}. A fate map smooths the answers over the 20 nearest clones. Map agreement is the Pearson correlation over clones between this map and the measured map, averaged over the five common fates. In the marker-removal test (\cref{fig:lineage}g), we remove every gene on the lists of the marker rule from the 30 genes of a prompt and fill the list with the next most raised genes. In the control, we replace the same number of random other genes.

\section{Additional analysis}\label{sec:additional}

\subsection{Answer options}

\noindent\begin{minipage}{\textwidth}\centering
  \includegraphics[width=\textwidth]{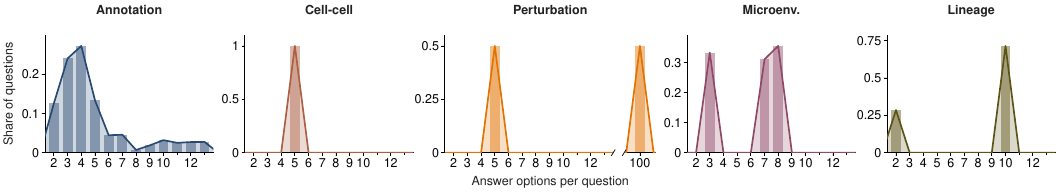}
  \captionof{figure}{\textbf{Number of answer options per question.} Share of the questions of each task by their number of answer options (bars), with the shares joined by a line. Response prediction lists 100 candidate genes, of which the model names 10 increased and 10 decreased genes. In cell annotation, the options below Level~1 depend on the model's answer one level up, so the panel counts the 2,468 questions that GPT-6.2 Astra was asked in its first run.}
  \label{fig:options}
\end{minipage}

\subsection{Learning curves}

\noindent\begin{minipage}{\textwidth}\centering
  \includegraphics[width=\textwidth]{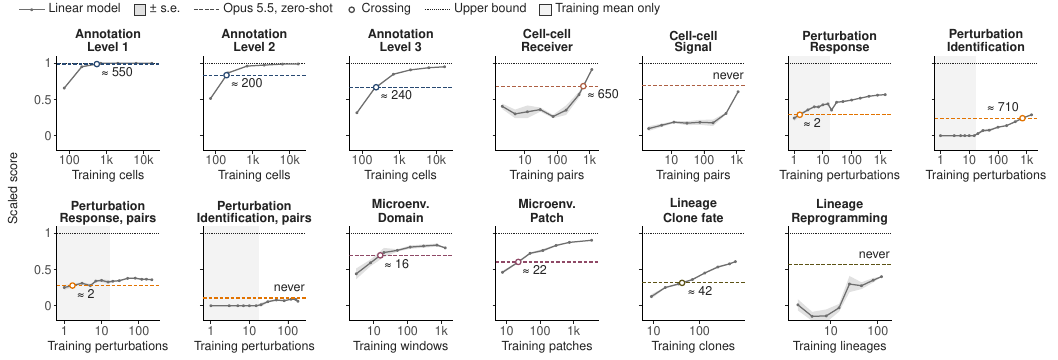}
  \captionof{figure}{\textbf{Learning curves of the linear model on all 13 subtasks.} Each panel shows the scaled score of the linear model against its number of training examples, with the zero-shot score of Opus 5.5 as a dashed line. Circles mark the training size at which the linear model reaches Opus 5.5, which gives the counts in \cref{fig:learning}b, and ``never'' marks a subtask in which the full training set does not reach Opus 5.5. In the shaded range, the linear model can only predict the mean training response. Scaled score: 0, random; 1, upper bound. Training pairs, cell type--cytokine pairs; in the panel titles, pairs means CRISPRa gene pairs. Gray band, $\pm$ s.e.\ over five random draws of the training set.}
  \label{fig:curves}
\end{minipage}

\subsection{Memorization}\label{sec:memorization}

\noindent\begin{minipage}{\textwidth}\centering
  \includegraphics[width=\textwidth]{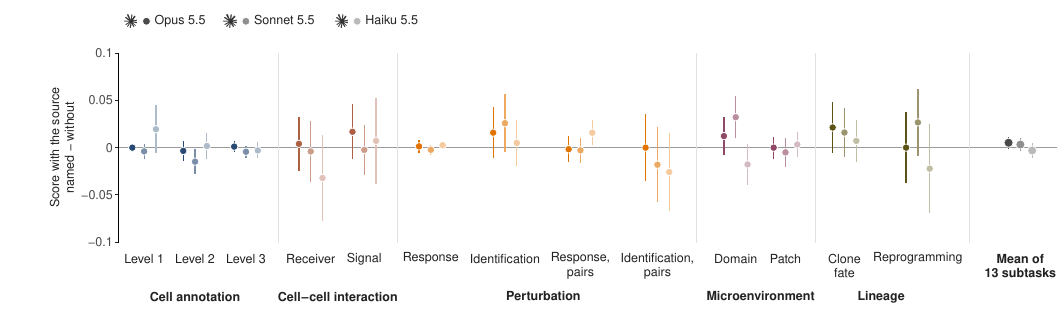}
  \captionof{figure}{\textbf{Effect of naming the source study in the prompt.} Opus~5.5, Sonnet~5.5, and Haiku~5.5 answer every question with and without an added line that names the source study. Dots, mean difference in score (named minus without) over questions; lines, 95\% intervals; pairs, CRISPRa gene pairs.}
  \label{fig:memorization}
\end{minipage}

\subsection{Knockdown similarity maps}

\noindent\begin{minipage}{\textwidth}\centering
  \includegraphics[width=\textwidth]{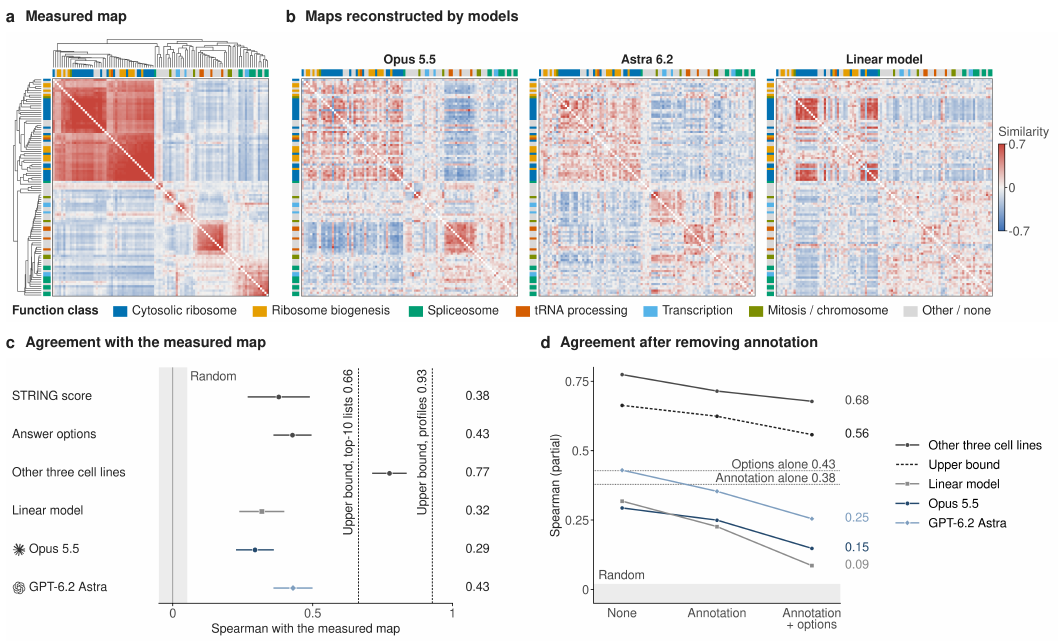}
  \captionof{figure}{\textbf{Knockdown similarity maps from response prediction answers.} Each response prediction answer (10 genes up, 10 down) is a vector over genes, from which the method's mean answer in the cell line is subtracted; the similarity of every pair of the 100 CRISPRi knockdowns forms a map. Color, Pearson $r$ for the measured map and cosine similarity for the reconstructed maps; side strips, function class shown in the prompt. \textbf{a}, Measured map in K562 cells. \textbf{b}, Maps reconstructed from the answers of Opus 5.5, GPT-6.2 Astra and the linear model. \textbf{c}, Spearman correlation with the measured map, pooled over the four cell lines, for maps from the STRING score of the two knocked-down genes, the answer options, the measured responses in the other three lines, the linear model and the two LLMs; dotted lines, upper bounds from the other half of each knockdown's cells (top-10 lists and full profiles). \textbf{d}, Partial Spearman correlation with the measured map after removing gene annotation and then also the answer options; dotted lines, annotation alone and options alone. Error bars, 95\% bootstrap intervals.}
  \label{fig:pertmap}
\end{minipage}

\subsection{Effect of cell line context in the perturbation task}

\noindent\begin{minipage}{\textwidth}\centering
  \includegraphics[width=0.667\textwidth]{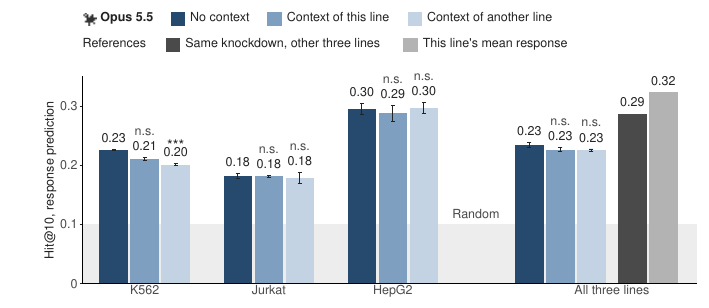}
  \captionof{figure}{\textbf{Effect of adding DepMap cell line context to response prediction in perturbation.} Opus~5.5 answers the 300 CRISPRi response prediction questions of K562, Jurkat, and HepG2 cells in three prompts: without context, with a DepMap summary of the question's own line, and with the summary of another of the three lines. The summary gives the TP53 status, the mutated cancer genes, the expression and CRISPR dependency of the knocked-down gene, and the expression of each candidate gene. Gray bars, references that read as a prediction the measured response to the same knockdown in the other three lines, or the line's mean response. Error bars, s.d.\ over three runs; gray band, random. Marks, each context against none, paired bootstrap over knockdown genes, Holm-corrected; n.s., not significant; * $p<0.05$, ** $p<0.01$, *** $p<0.001$.}
  \label{fig:depmap}
\end{minipage}

\subsection{Tissue change after treatment}

\noindent\begin{minipage}{\textwidth}\centering
  \includegraphics[width=\textwidth]{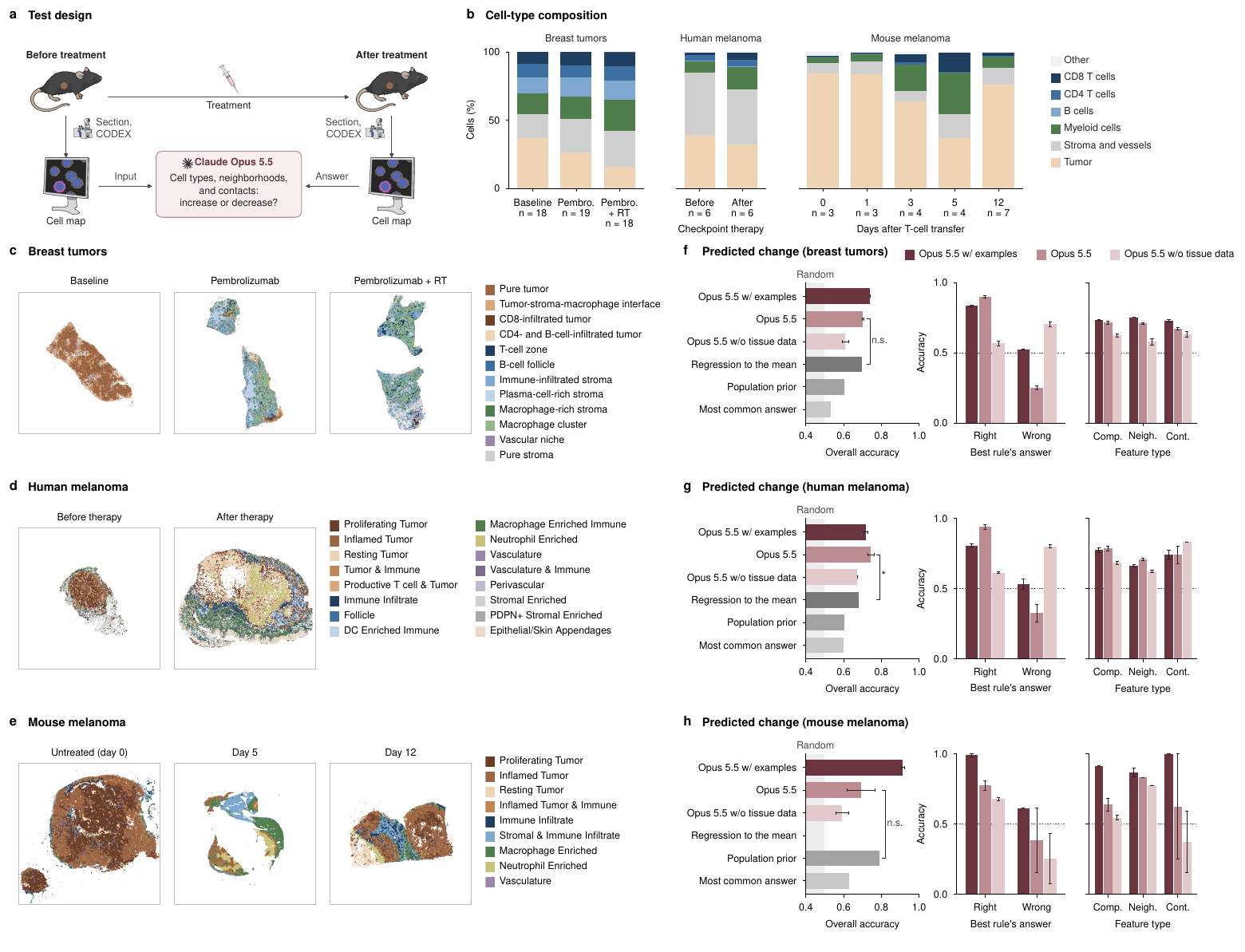}
  \captionof{figure}{\textbf{Predicting tissue change after treatment.} From an earlier biopsy, in which every cell has a type and a neighborhood, Opus~5.5 predicts whether each feature (the proportion of a cell type, the proportion of cells in a kind of neighborhood, or the contact between two cell types) increases or decreases by the next biopsy. \textbf{a}, Test design: each sample is sectioned and imaged by CODEX into a map of cells; the earlier map is the input, and the later map gives the answer. Only reproducible changes of at least 0.25 s.d.\ are scored. An example prompt is given in \cref{sec:prompts-treatment}. \textbf{b}, Mean cell-type composition at each time point of breast tumors, sampled at baseline, after one cycle of pembrolizumab, and after a second cycle with radiotherapy~\citep{shiao2024}; of human melanoma, before and after checkpoint therapy~\citep{hickey2023}; and of mouse melanoma, before and 1 to 12 days after transfer of tumor-specific T cells, with different mice on each day~\citep{hickey2023}. In mice, days 1, 3, 5, and 12 are each compared with day 0. n, patients or mice. \textbf{c}--\textbf{e}, Maps of one patient (c, d) or of one tumor per time point (e). Each cell is colored by its neighborhood, and the maps of a row share one scale. \textbf{f}--\textbf{h}, Accuracy on 808, 147, and 62 scored questions, overall (left), split by whether the best rule is right (middle), and by feature type (right; Comp., composition; Neigh., neighborhoods; Cont., contacts). Examples are the measured changes of the other patients, or of the other days in mice. Regression to the mean predicts a fall for a value above the other patients' median and a rise below it; the population prior gives the most common direction among the other patients or days. The best rule is regression to the mean in human tumors and the population prior in mice, where regression to the mean is not defined. Error bars, s.d.\ over three runs; gray band and dotted lines, random. Pembro., pembrolizumab; RT, radiotherapy. Brackets in f--h, Opus~5.5 against the best rule, paired bootstrap over patients (mice: days); n.s., not significant; * $p<0.05$, ** $p<0.01$, *** $p<0.001$.}
  \label{fig:treatchange}
\end{minipage}

\subsection{Effect of answer format in the lineage task}

\noindent\begin{minipage}{\textwidth}\centering
  \includegraphics[width=\textwidth]{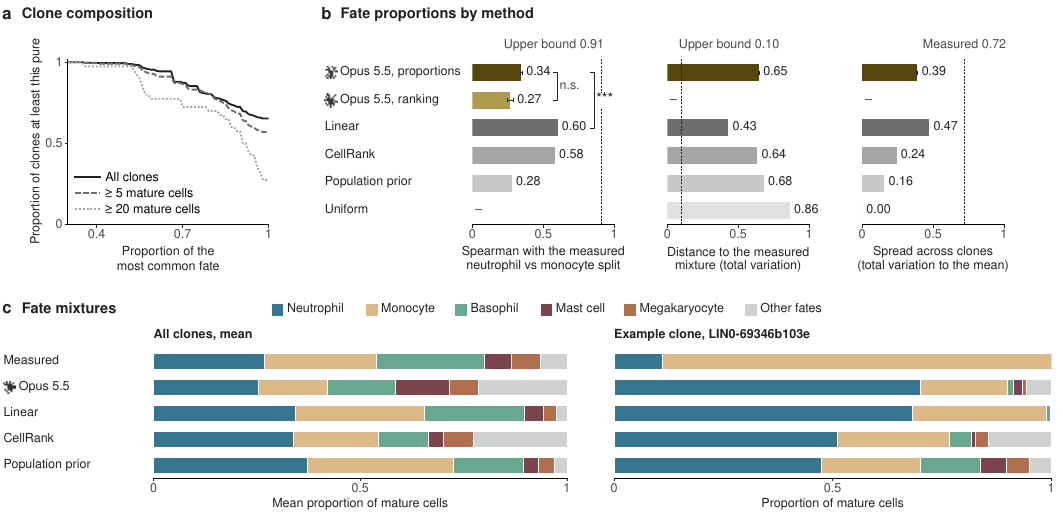}
  \captionof{figure}{\textbf{Effect of asking for fate proportions instead of a ranking in lineage.} Opus~5.5 answers the 375 clone fate prediction questions twice. The benchmark prompt asks it to rank the 10 fates, and a second prompt asks for the proportion of each fate. \textbf{a}, Proportion of clones (y axis) whose most common fate reaches at least a given proportion of their mature cells (x axis). Lines show all 375 clones, the 237 clones with at least 5 mature cells, and the 40 clones with at least 20. \textbf{b}, Agreement with the measured fates, in three plots. Left, Spearman correlation of the neutrophil versus monocyte split (the neutrophil proportion among neutrophils and monocytes) with the measured split, over the 226 clones with either fate; a ranking gives 1 when neutrophil is ranked above monocyte and 0 otherwise. Middle, total variation distance to the measured proportions. Right, spread across clones, as the mean total variation distance of each clone's proportions to the method's mean. \textbf{c}, Fate proportions averaged over the 375 clones (left) and for one clone whose distance for Opus~5.5 is near the median (right). On average, Opus~5.5 gives monocytes and basophils lower proportions than measured (0.17 each, against 0.27 and 0.26) and puts 0.22 of each clone on rarely seen fates, against 0.07 measured. Opus~5.5, mean of three runs; error bars, s.d.\ over three runs. Brackets in b, paired bootstrap over clones, Holm-corrected; n.s., not significant; * $p<0.05$, ** $p<0.01$, *** $p<0.001$.}
  \label{fig:fateshares}
\end{minipage}

\definecolor{taskann}{HTML}{193A99}\definecolor{taskcci}{HTML}{9A3322}\definecolor{taskpert}{HTML}{F4A437}
\definecolor{taskme}{HTML}{B448A9}\definecolor{tasklin}{HTML}{81880E}\definecolor{promptbg}{HTML}{F4F4F4}\colorlet{promptgray}{black!55}
\lstdefinestyle{prompt}{basicstyle=\ttfamily\scriptsize, columns=fullflexible, keepspaces=true, upquote=true,
  breaklines=true, breakatwhitespace=true, breakindent=1.2em, showstringspaces=false,
  literate={—}{{\textrm{\textemdash}}}1 {-}{{\char45}}1, moredelim=[s][\color{black!50}]{[...}{...]}}
\newtcblisting{promptbox}[2][promptgray]{listing only, listing options={style=prompt}, breakable, enhanced, arc=2pt, boxrule=0pt,
  frame hidden, colback=promptbg, left=8pt, right=6pt, top=4pt, bottom=4pt, before skip=6pt, after skip=10pt,
  borderline west={2.2pt}{0pt}{#1}, title={#2}, fonttitle=\sffamily\bfseries\small, coltitle=#1!80!black,
  colbacktitle=promptbg, attach title to upper, after title={\par\smallskip}}

\section{Prompts}\label{sec:prompts}

Every request carries the system prompt and the instruction text below, followed by the question.

\begin{tcolorbox}[breakable, enhanced, arc=2pt, boxrule=0pt, frame hidden, colback=promptbg, left=8pt, right=6pt, top=4pt, bottom=4pt,
  before skip=6pt, after skip=10pt, borderline west={2.2pt}{0pt}{promptgray}, title={System prompt and instruction text},
  fonttitle=\sffamily\bfseries\small, coltitle=promptgray!80!black, colbacktitle=promptbg, attach title to upper, after title={\par\smallskip}]
{\sffamily\footnotesize\color{promptgray}System prompt}\par
\begin{lstlisting}[style=prompt, aboveskip=1pt, belowskip=6pt]
You are answering questions of a scientific benchmark. Follow the instructions in the user's message.
\end{lstlisting}
{\sffamily\footnotesize\color{promptgray}Instruction text, sent before every question}\par
\begin{lstlisting}[style=prompt, aboveskip=1pt, belowskip=0pt]
You are answering one question of a scientific benchmark. Do not use any tool. Answer using only the question text below and your own knowledge. Your final message must be only the JSON object the question asks for: no explanation, no code fences.

=== QUESTION ===
\end{lstlisting}
\end{tcolorbox}

\subsection{Prompts of each subtask}\label{sec:prompts-examples}

The boxes show one prompt of each subtask, exactly as the models received it. Each list of 30 genes is shortened to its first three genes and its last gene, and \texttt{[...~26 more genes~...]} marks the cut. Lists of cells are shortened in the same way. 

\begin{promptbox}[taskann]{Cell annotation, Level~1}
Below is the average gene expression of one cluster of cells from a single-cell dataset. Decide what kind of cell the cluster is.

Dataset: human blood (peripheral blood mononuclear cells), single-cell RNA sequencing.

Genes (the 30 genes most raised in this cluster compared with the average cell of the dataset; the number is the fold over that average):
1. LDHB (1.6x) - Enables L-lactate dehydrogenase (NAD+) activity and identical protein binding activity. Involved in lactate metabolic process. Located in cytosol; membrane raft; and mitochondrial inner membrane. Part of oxidoreductase complex. Implicated in inherited metabolic disorder.
2. IL7R (1.6x) - Enables interleukin-7 receptor activity. Involved in several processes, including interleukin-7-mediated signaling pathway; positive regulation of cell population proliferation; and positive regulation of receptor signaling pathway via STAT. Is active in plasma membrane.
3. TRAC (1.5x) - Contributes to MHC class II receptor activity. Involved in T cell receptor signaling pathway. Part of alpha-beta T cell receptor complex. Is active in plasma membrane. Implicated in immunodeficiency 7.
[... 26 more genes ...]
30. RPS29 (1.3x) - Enables zinc ion binding activity. A structural constituent of ribosome. Involved in cytoplasmic translation. Located in cytosol and endoplasmic reticulum. Part of cytosolic small ribosomal subunit. Implicated in Diamond-Blackfan anemia 13.

Options:
- DC
- ILC
- Platelet
- B cell
- Erythrocyte
- Progenitor cell
- NK cell
- T cell
- Monocyte

Reply with a JSON object of this form: {"answer": "<one of the options, copied exactly as written>"}
\end{promptbox}

\begin{promptbox}[taskann]{Cell annotation, Level~2}
Below is the average gene expression of one cluster of cells from a single-cell dataset. Decide what kind of cell the cluster is.

Dataset: human blood (peripheral blood mononuclear cells), single-cell RNA sequencing.
This cluster is part of a larger cluster that was annotated as T cell in the previous step; the cells of that larger cluster were clustered again. The question is which kind of T cell this cluster is.

Genes (the 30 genes most raised in this cluster compared with the average cell of the dataset; the number is the fold over that average):
1. RTKN2 (3.5x) - Involved in adaptive immune response and intracellular signal transduction. Located in cytoplasm and nucleus.
2. IL32 (2.4x) - Acts upstream of or within positive regulation of type III interferon production. Located in membrane. Implicated in several diseases, including chronic cervicitis; encephalomyelitis; hepatitis B; leishmaniasis (multiple); and osteoporosis.
3. TIGIT (2.3x) - Enables identical protein binding activity; signaling receptor activity; and signaling receptor binding activity. Involved in negative regulation of interleukin-12 production; negative regulation of natural killer cell mediated cytotoxicity; and positive regulation of interleukin-10 production.
[... 26 more genes ...]
30. SYNE2 (1.5x) - Enables cytoskeleton-nuclear membrane anchor activity. Involved in centrosome localization and nuclear migration. Located in several cellular components, including cell projection membrane; focal adhesion; and nucleus. Part of meiotic nuclear membrane microtubule tethering complex.

Options:
- Naive CD4 T cell
- gdT
- Memory CD4 T cell
- Proliferating T cell
- CD8aa
- DN T cell
- MAIT
- Memory CD8 T cell
- Naive CD8 T cell
- Treg

Reply with a JSON object of this form: {"answer": "<one of the options, copied exactly as written>"}
\end{promptbox}

\begin{promptbox}[taskann]{Cell annotation, Level~3}
Below is the average gene expression of one cluster of cells from a single-cell dataset. Decide what kind of cell the cluster is.

Dataset: human blood (peripheral blood mononuclear cells), single-cell RNA sequencing.
This cluster is part of a larger cluster that was annotated as Treg in the previous step; the cells of that larger cluster were clustered again. The question is which kind of Treg this cluster is.

Genes (the 30 genes most raised in this cluster compared with the average cell of the dataset; the number is the fold over that average):
1. RTKN2 (3.3x) - Involved in adaptive immune response and intracellular signal transduction. Located in cytoplasm and nucleus.
2. TIGIT (1.9x) - Enables identical protein binding activity; signaling receptor activity; and signaling receptor binding activity. Involved in negative regulation of interleukin-12 production; negative regulation of natural killer cell mediated cytotoxicity; and positive regulation of interleukin-10 production.
3. IKZF2 (1.9x) - Enables DNA-binding transcription factor activity. Predicted to be involved in cochlear outer hair cell electromotile response; regulation of transcription by RNA polymerase II; and sensory perception of sound.
[... 26 more genes ...]
30. MLLT3 (1.4x) - Enables several functions, including chromatin binding activity; histone H3 reader activity; and histone binding activity. Involved in several processes, including hematopoietic stem cell differentiation; positive regulation of DNA-templated transcription; and regulation of stem cell division.

Options:
- GZMK+ memory CD4 Treg
- Memory CD8 Treg
- Naive CD4 Treg
- Memory CD4 Treg
- KLRB1+ memory CD8 Treg
- KLRB1+ memory CD4 Treg

Reply with a JSON object of this form: {"answer": "<one of the options, copied exactly as written>"}
\end{promptbox}

\begin{promptbox}[taskcci]{Cell--cell interaction, receiver prediction}
Mice were each injected with one signalling protein (a cytokine) or with salt water (PBS). Four hours later, the immune cells of the lymph nodes draining the injection site were measured by single-cell RNA sequencing, and each kind of cell was compared with the same kind of cell in the PBS mice.

The injected signal: IL-18.

Below are five kinds of immune cells of the lymph node, called A to E, as they are without the signal.

Cells A. Genes (the 30 genes most raised in this kind of cell compared with the average of 14 lymph-node immune cell types, at rest (PBS mice); the number is the fold over that average):
1. Ikzf2 (5.8x)
2. Izumo1r (4.3x)
3. Tnfrsf4 (3.8x)
[... 26 more genes ...]
30. Nrp1 (2.2x)

Cells B. Genes (the 30 genes most raised in this kind of cell compared with the average of 14 lymph-node immune cell types, at rest (PBS mice); the number is the fold over that average):
1. Siglech (8.3x)
2. Ly6d (8.1x)
3. Bst2 (7.8x)
[... 26 more genes ...]
30. Cd300c (3.2x)

Cells C. Genes (the 30 genes most raised in this kind of cell compared with the average of 14 lymph-node immune cell types, at rest (PBS mice); the number is the fold over that average):
1. Igfbp4 (3.5x)
2. Lef1 (3.2x)
3. Trbc1 (3.0x)
[... 26 more genes ...]
30. Arhgef1 (1.8x)

Cells D. Genes (the 30 genes most raised in this kind of cell compared with the average of 14 lymph-node immune cell types, at rest (PBS mice); the number is the fold over that average):
1. Cd8b1 (4.6x)
2. Dapl1 (3.4x)
3. Cd8a (3.1x)
[... 26 more genes ...]
30. Ctla2a (1.8x)

Cells E. Genes (the 30 genes most raised in this kind of cell compared with the average of 14 lymph-node immune cell types, at rest (PBS mice); the number is the fold over that average):
1. Gzma (11.3x)
2. Nkg7 (7.6x)
3. Xcl1 (6.8x)
[... 26 more genes ...]
30. Klra9 (2.7x)

Which ONE kind of cell changed its gene expression most in response to IL-18? Reply with JSON only: {"answer": "A"}, with one letter from A to E.
\end{promptbox}

\begin{promptbox}[taskcci]{Cell--cell interaction, signal prediction}
Mice were each injected with one signalling protein (a cytokine) or with salt water (PBS). Four hours later, the immune cells of the lymph nodes draining the injection site were measured by single-cell RNA sequencing, and each kind of cell was compared with the same kind of cell in the PBS mice.

Below is one kind of immune cell of the lymph node, as it is without any signal. Genes (the 30 genes most raised in this kind of cell compared with the average of 14 lymph-node immune cell types, at rest (PBS mice); the number is the fold over that average):
1. Ccl5 (7.8x)
2. Epsti1 (7.8x)
3. Zmynd15 (5.8x)
[... 26 more genes ...]
30. Gyg (3.3x)

Five signalling proteins, each injected into separate mice:
- LIF
- IL-21
- IL-12
- IL-33
- IL-10

Which ONE of them changed this kind of cell's gene expression most? Reply with JSON only: {"answer": "<protein>"}, with the protein written exactly as in the list.
\end{promptbox}

\begin{promptbox}[taskpert]{Perturbation, response prediction}
Below is a perturbation experiment on one cell line. Predict how the cells respond.

Cell line: K562 (human chronic myelogenous leukaemia cell line).

Experiment: single-cell RNA sequencing (Perturb-seq) about 6 days after CRISPR interference (CRISPRi) knockdown; each cell carries one guide RNA; the response is the change of a gene's mean expression in the perturbed cells compared with non-targeting control cells of the same experiment.

Perturbation: CRISPRi knockdown of NOL11.
Function class of NOL11: Ribosome biogenesis.

Candidate genes (100, in random order): GABPB1-AS1, PRDX1, STMN1, BLVRB, ASAH1, HBA1, HSPD1, TUBA1C, C1QBP, CKB, NUCLEOLIN, FTL, ATP5MC3, KRT10-AS1, LGALS1, TMSB4X, SDF2L1, TUBB, SACK1A, ATP5MC1, PPP1R14A, TFRC, SNHG5, UCA1, PRSS57, HSPE1, HSP90AA1, RPL13A, HBZ, EEF1A1, MDK, SNHG29, APOE, RPS6, H1-5, EIF1, PPDPF, ACTG1, ATP5F1D, H4C3, GP1BB, RPL12, XBP1, S100A11, NPM1, ZNF431, RPS9, DANCR, GYPB, H1-3, NEAT1, RPL7A, GYPA, RPS27, FADS1, GAPDH, H1-2, MALAT1, RPL10, HSP90B1, HSPA8, FABP5, RPL23, ATF4, RPS3, ZFAS1, PRKAR2B, MARCKSL1, UBE2S, EIF5, EMP3, MTHFD2, TSC22D1, TOP2A, ODC1, RPL3, RFESD, BTG1, CPEB4, PTMA, SRM, VIM, CBX5, HSPA5, CALR, TPT1, ATP5IF1, FTH1, TMSB10, HBG2, CENPF, H2AC6, TIMP1, GSTP1, HSP90AB1, GAS5, LAPTM5, H2AZ1, SLC25A6, TXNIP

Question: which 10 of the candidate genes increase most, and which 10 decrease most, in mean expression after this perturbation? List each set from the strongest change to the weakest.

Reply with a JSON object of this form: {"increase": ["<gene>", ...], "decrease": ["<gene>", ...]} with exactly 10 genes in each list, genes copied exactly from the candidate list, no gene in both lists.
\end{promptbox}

\begin{promptbox}[taskpert]{Perturbation, perturbation identification}
Below is the response of one cell line to an unknown perturbation. Decide which perturbation it was.

Cell line: K562 (human chronic myelogenous leukaemia cell line).

Experiment: single-cell RNA sequencing (Perturb-seq) about 6 days after CRISPR interference (CRISPRi) knockdown; each cell carries one guide RNA; the response is the change of a gene's mean expression in the perturbed cells compared with non-targeting control cells of the same experiment.

Measured response, compared with control cells (fold change of the mean expression, strongest first):
Increased (10): HBZ 3.64x, BLVRB 2.00x, GYPB 1.96x, GSTP1 1.68x, GYPA 1.63x, TSC22D1 1.62x, TXNIP 1.62x, UROD 1.57x, SLC25A37 1.55x, CCDC34 1.52x
Decreased (10): SNHG5 0.51x, RPL3 0.60x, EEF1A1 0.64x, SLC25A6 0.66x, TPT1 0.66x, RPS3 0.66x, RPL13A 0.68x, RPS9 0.69x, RPL12 0.69x, H1-2 0.69x

Options (CRISPRi knockdown of the named gene; exactly one is the true perturbation):
- RPS8 — Cytosolic ribosome
- GRPEL1 — no class assigned
- DDX51 — no class assigned
- RPL6 — Cytosolic ribosome
- NOL11 — Ribosome biogenesis

Question: which perturbation was it? Rank all five options from the most likely to the least likely.

Reply with a JSON object of this form: {"ranking": ["<option name>", "<option name>", "<option name>", "<option name>", "<option name>"]}, names copied exactly as written before the "—".
\end{promptbox}

\begin{promptbox}[taskpert]{Perturbation, response prediction for gene pairs}
Below is a perturbation experiment on one cell line. Predict how the cells respond.

Cell line: K562 (human chronic myelogenous leukaemia cell line).

Experiment: single-cell RNA sequencing (Perturb-seq) after CRISPR activation (CRISPRa); each cell carries guide RNAs that switch on one gene, or two genes at once, from its own locus; the response is the change of a gene's mean expression in the perturbed cells compared with control cells (non-targeting guides) of the same experiment.

Perturbation: CRISPRa activation of AHR and FEV together.

Candidate genes (100, in random order): PRDX1, BID, HSPD1, HSP90AB1, GYPB, PRDX4, IFITM2, YBX1, PSMB2, PHB1, PPP1R14A, GYPA, RPSA, RPLP0, RAN, GAL, UBE2S, MALAT1, UFD1, GCSH, TUBA1B, NENF, APOE, H4C3, SNRPB2, H2AZ1, RGS10, NDUFA12, VIM, FTH1, PTMA, GYPC, PTMS, BTG1, JPT1, H1-2, ENO1, CLIC1, PDE4DIP, CD99, SH3BGRL3, PYCARD, PRSS57, PRKAR2B, RPS3A, SLC25A37, SET, NDUFC2, RP11-717F1.1, SRM, MYL4, GPSM3, NOP16, PSMB1, HBZ, GAPDH, RPL15, RPL18A, EBNA1BP2, CYCS, H2BC11, PRMT1, TMSB4X, NME1, TIMM10, APOC1, MARCKSL1, HMGB1, FABP5, ATF7IP2, EEF1A1, SLIRP, PSMG1, MDK, GSTP1, NUCLEOLIN, DDX21, CACYBP, TCP1, RANBP1, ATP6V0B, NDUFAF2, NEAT1, HSPE1, SMYD3, KCNH2, PSMA4, TESC, EMP3, ERVH-3, ERVE-5, PA2G4, C1QBP, HSP90AA1, HBG2, HBG1, DSCR8, MYC, CYBA, S100A11

Question: which 10 of the candidate genes increase most, and which 10 decrease most, in mean expression after this perturbation? List each set from the strongest change to the weakest.

Reply with a JSON object of this form: {"increase": ["<gene>", ...], "decrease": ["<gene>", ...]} with exactly 10 genes in each list, genes copied exactly from the candidate list, no gene in both lists.
\end{promptbox}

\begin{promptbox}[taskpert]{Perturbation, perturbation identification for gene pairs}
Below is the response of one cell line to an unknown perturbation. Decide which perturbation it was.

Cell line: K562 (human chronic myelogenous leukaemia cell line).

Experiment: single-cell RNA sequencing (Perturb-seq) after CRISPR activation (CRISPRa); each cell carries guide RNAs that switch on one gene, or two genes at once, from its own locus; the response is the change of a gene's mean expression in the perturbed cells compared with control cells (non-targeting guides) of the same experiment.

Measured response, compared with control cells (fold change of the mean expression, strongest first):
Increased (10): HBG2 10.91x, HBG1 7.05x, SH3BGRL3 5.38x, MALAT1 5.36x, HBZ 3.40x, GYPB 3.23x, NEAT1 2.99x, TESC 2.88x, SLC25A37 2.48x, RGS10 2.27x
Decreased (10): GAL 0.47x, MARCKSL1 0.54x, APOC1 0.54x, HSPE1 0.57x, KCNH2 0.60x, HSPD1 0.61x, VIM 0.61x, RPSA 0.62x, MYC 0.62x, FABP5 0.62x

Options (CRISPRa activation of the two named genes together; exactly one is the true perturbation):
- AHR + FEV
- RHOXF2 + ZBTB25
- PTPN12 + UBASH3B
- FEV + ISL2
- CEBPB + LYL1

Question: which perturbation was it? Rank all five options from the most likely to the least likely.

Reply with a JSON object of this form: {"ranking": ["<option>", "<option>", "<option>", "<option>", "<option>"]}, each option copied exactly as written.
\end{promptbox}

\begin{promptbox}[taskme]{Microenvironment, domain recognition (averaged form)}
The numbers below come from one thin section of human colon tissue (the sample can contain normal mucosa, adenoma and carcinoma). The section was measured with imaging spatial transcriptomics, which counts the RNA molecules of about 19,000 genes in every cell.

Below is the average gene expression of 80 cells that lie close together in one area of the section.

Genes (the 30 genes most raised in these cells compared with the average cell of the section; the number is the fold over that average; chosen from about 4,000 informative genes):
1. OLFM4 (3.7x)
2. TUBA1C (3.3x)
3. ATP1B1 (3.0x)
[... 26 more genes ...]
30. LDLRAD3 (2.0x)

Which tissue is this area? Rank these from most to least likely: normal mucosa, adenoma, carcinoma.

Reply with JSON only: {"tissue": ["most likely", "second", "third"]}.
\end{promptbox}

\begin{promptbox}[taskme]{Microenvironment, patch recognition (averaged form)}
The numbers below come from one thin section of a human lymph node. The section was measured with imaging spatial transcriptomics, which counts the RNA molecules of about 6,000 genes (a fixed panel) in every cell.

Below is the average gene expression of a small patch of tissue: a target cell and every cell within 3 contact steps of it (49 cells in all; 1 step = touching the target; 2 steps = touching a cell that touches it; and so on).

Genes (the 30 genes most raised in these cells compared with the average cell of the section; the number is the fold over that average):
1. CR2 (7.9x)
2. H3C2 (6.3x)
3. CLU (5.1x)
[... 26 more genes ...]
30. COL6A2 (2.1x)

What kind of tissue area is this patch? Rank all of these areas from most to least likely:
- B-cell follicle (mostly B cells)
- T-cell zone (CD4 T cells with fibroblastic reticular cells)
- germinal centre (germinal-centre B cells with B cells)
- mixed B-cell and T-cell area (B cells, CD4 T cells and fibroblastic reticular cells)
- stromal and vascular area (fibroblastic reticular cells, macrophages, pericytes)
- plasma-cell-rich area (plasma cells with stromal cells)
- interferon-stimulated area (mostly interferon-stimulated cells)

Reply with JSON only: {"areas": [the area names, most likely first]}, using the names exactly as written.
\end{promptbox}

\begin{promptbox}[taskme]{Microenvironment, patch recognition (cell-list form)}
The cells below come from one thin section of a human lymph node. The section was measured with imaging spatial transcriptomics, which counts the RNA molecules of about 6,000 genes (a fixed panel) in every cell. Each cell is shown as its total number of detected RNA molecules and its most-detected genes with their counts. Counts are low, and a few molecules in a cell can come from the cells touching it.

Below is a small patch of tissue: a target cell and every cell within 3 contact steps of it (1 step = touching the target; 2 steps = touching a cell that touches it; and so on).

Target cell: 2373 RNA molecules; PTEN 65, TMSB4X 54, CLU 37, [... 46 more genes ...], BTG1 4
- 1 step (touching the target): 1646 RNA molecules; PTEN 75, TMSB4X 42, CLU 26, [... 16 more genes ...], COX1 9
- 1 step (touching the target): 1509 RNA molecules; PTEN 71, TMSB4X 35, HLA-DRB 33, [... 16 more genes ...], A1BG 7
[... 45 more cells ...]
- 3 steps: 1592 RNA molecules; PTEN 38, CD74 23, COX1 22, [... 16 more genes ...], PSAP 7

What kind of tissue area is this patch? Rank all of these areas from most to least likely:
- B-cell follicle (mostly B cells)
- T-cell zone (CD4 T cells with fibroblastic reticular cells)
- germinal centre (germinal-centre B cells with B cells)
- mixed B-cell and T-cell area (B cells, CD4 T cells and fibroblastic reticular cells)
- stromal and vascular area (fibroblastic reticular cells, macrophages, pericytes)
- plasma-cell-rich area (plasma cells with stromal cells)
- interferon-stimulated area (mostly interferon-stimulated cells)

Reply with JSON only: {"areas": [the area names, most likely first]}, using the names exactly as written.
\end{promptbox}

\begin{promptbox}[tasklin]{Lineage, clone fate prediction}
Below is the gene expression of early blood progenitor cells, measured two days after mouse blood stem and progenitor cells were barcoded and put into a culture where they differentiate. All cells shown belong to one clone: they descend from one barcoded starting cell, and they are still undifferentiated at day 2. Decide which mature cell types the clone's descendants will become by days 4 and 6.

Sample: mouse haematopoietic stem and progenitor cells, starting population Lin- Kit+ Sca1+ (stem and multipotent progenitor cells), cultured with a broad cytokine mix; single-cell RNA sequencing. The values are the average of the clone's 1 undifferentiated day-2 cell.

Genes (the 30 genes most raised in these cells compared with the average undifferentiated cell at day 2, among the 2,000 genes that vary most between day-2 progenitors; the number is the fold over that average):
1. Tk1 (3.8x)
2. H2-Q7 (3.3x)
3. Obsl1 (2.7x)
[... 26 more genes ...]
30. Igtp (1.8x)

Mature cell types:
- monocyte
- eosinophil
- plasmacytoid dendritic cell
- basophil
- megakaryocyte
- erythroid cell
- neutrophil
- lymphoid cell
- migratory dendritic cell (Ccr7+)
- mast cell

Rank all 10 types by the share of the clone's mature descendants they will make, largest share first. Reply with JSON only: {"fates": ["largest share", "second", ..., "smallest share"]}, using the type names exactly as written in the list.
\end{promptbox}

\begin{promptbox}[tasklin]{Lineage, reprogramming prediction}
Mouse embryonic fibroblasts were pushed towards another cell type, induced endoderm progenitors (iEPs: gut-like epithelial progenitor cells), by making them express two transcription factors, Hnf4a and Foxa1. This direct reprogramming works for only some cells: by days 15 to 28 some lineages have become iEPs, while others stay fibroblast-like or stop in between. The cells were marked with heritable barcodes on day 0 and again on day 3, so the descendants of one marked cell (its clone) can be found later.

Below is the gene expression of one clone's early cells, which are not yet reprogrammed. Decide what most of the clone's descendants will be on days 15 to 28.

Sample: mouse embryonic fibroblasts during Hnf4a + Foxa1 reprogramming; single-cell RNA sequencing. The values are the average of the clone's 3 early cells, sampled on day 3, day 6 and day 9.

Genes (the 30 genes most raised in these cells compared with the average cell sampled on the same day, among the 2,000 genes that vary most between early cells; the number is the fold over that average):
1. Il1rn (2.9x)
2. Itga2 (2.9x)
3. Il1rl1 (2.7x)
[... 26 more genes ...]
30. Pcdh17 (1.8x)

Outcomes:
- not reprogrammed (fibroblast-like or in between)
- reprogrammed (induced endoderm progenitor, iEP)

Rank the two outcomes by the share of the clone's day-15 to day-28 cells they will make, larger share first. Reply with JSON only: {"fates": ["larger share", "smaller share"]}, using the outcome names exactly as written in the list.
\end{promptbox}

\subsection{Prompts of tissue treatment}\label{sec:prompts-treatment}

The box shows the prompt in the test of \cref{fig:treatchange}, for one breast tumor before the first cycle of pembrolizumab. The prompt with examples replaces the map with the earlier and later values of every feature in the other patients, and the prompt without tissue data keeps only the tumor, the treatment, the definitions, and the list of features. Lists and the map are shortened as above.

\begin{promptbox}[taskme]{Tissue change after treatment}
Below is one biopsy of a primary triple-negative breast cancer, imaged by CODEX multiplexed immunofluorescence. Every cell was assigned a cell type, and every cell was assigned a cellular neighborhood from the cell types around it. This biopsy was taken before treatment. The next biopsy of the same tumor was taken after one cycle of pembrolizumab (anti-PD-1).

Cell types (share of all 272,332 cells in the section):
- share of tumor (epithelial) cells: 23.8% (other patients' median 34.9%)
- share of stromal cells: 11.3% (other patients' median 15.7%)
- share of macrophages: 21.0% (other patients' median 14.8%)
[... 8 more cell types ...]
- share of follicular helper T cells (Tfh): 2.8% (other patients' median 1.2%)

Cellular neighborhoods (share of all cells that sit in each kind of neighborhood):
- neighborhood pure tumor: 4.1% (other patients' median 4.0%)
- neighborhood tumor-stroma-macrophage interface: 11.0% (other patients' median 17.9%)
- neighborhood macrophage-rich stroma: 2.3% (other patients' median 2.0%)
[... 8 more neighborhoods ...]
- neighborhood CD4- and B-cell-infiltrated tumor: 9.5% (other patients' median 9.1%)

Contacts between cell types:
- CD8 among tumor-cell neighbors: 0.123 (other patients' median 0.043); average share of CD8 T cells among the 10 nearest neighbors of a tumor cell
- immune cells among tumor-cell neighbors: 0.353 (other patients' median 0.307); average share of immune cells (T, B, plasma cells, macrophages) among the 10 nearest neighbors of a tumor cell
- tumor cells among CD8 neighbors: 0.166 (other patients' median 0.199); average share of tumor cells among the 10 nearest neighbors of a CD8 T cell
[... 3 more contacts ...]
- Tregs among CD8 neighbors: 0.040 (other patients' median 0.033); average share of Tregs among the 10 nearest neighbors of a CD8 T cell

Map of the section, each character showing the most common neighborhood in that square:
A = pure tumor (tumor cells only)
B = tumor-stroma-macrophage interface (tumor cells mixed with stromal cells and macrophages)
C = macrophage-rich stroma (stromal cells and macrophages)
[... 8 more neighborhoods ...]
L = CD4- and B-cell-infiltrated tumor (tumor cells mixed with CD4 T cells and B cells)
. = few or no cells

Region 1 (141,044 cells):
..........BLLF..
..........BFBBF.
.......FFDBIBIDD
......FFFBBBIJDD
.....FBFIFBEEID.
.....LFFIJIDED..
[... 12 more rows ...]

[... Region 2 (131,288 cells), 13 rows ...]

For each feature below, decide whether it will increase or decrease from this biopsy to the next biopsy of the same tumor. Shares refer to the whole section; contacts and neighborhoods are defined above.

Features:
- share of tumor (epithelial) cells
- share of stromal cells
- share of macrophages
[... 27 more features ...]
- Tregs among CD8 neighbors

Reply with JSON only: {"<feature>": "increase" or "decrease", ...}, with every feature listed above, using the feature names exactly as written.
\end{promptbox}

\end{document}